\pdfoutput=1
\documentclass[letterpaper]{article} 
\usepackage{aaai2027}  
\nocopyright
\usepackage[hyphens]{url}  
\usepackage{graphicx} 
\usepackage{natbib}  
\usepackage{caption} 
\usepackage{algorithm}
\usepackage{algorithmic}

\usepackage{booktabs}

\usepackage{siunitx}
\usepackage{multirow}
\usepackage{amsmath}
\usepackage{amssymb}
\usepackage{mathrsfs}
\newtheorem{proposition}{Proposition}

\title{CoPE: Correcting Propagated and Coupled Compression Errors for Post-Training LLM Pruning}

\author {
    Heming Lu\textsuperscript{\rm 1}\equalcontrib,
    Chao Zhang\textsuperscript{\rm 1}\equalcontrib,
    Hang Zou\textsuperscript{\rm 2},
    Li Wang\textsuperscript{\rm 3},
    Samson Lasaulce\textsuperscript{\rm 4},
    Lingyan Zhang\textsuperscript{\rm 1}\corresponding,
    Kehua~Guo\textsuperscript{\rm 1,5},
    Merouane Abdelkader Debbah\textsuperscript{\rm 2}
}
\affiliations {
    \textsuperscript{\rm 1}School of Computer Science and Engineering, Central South University\\
    \textsuperscript{\rm 2}Research Institute for Digital Future, Khalifa University, Abu Dhabi, UAE\\
    \textsuperscript{\rm 3}School of Mathematics and Statistics, Central South University\\
    \textsuperscript{\rm 4}CRAN, University of Lorraine, CNRS, Nancy, France\\
    \textsuperscript{\rm 5}School of Artificial Intelligence, Central South University\\
    heminglu@csu.edu.cn, lingyan\_zhang@csu.edu.cn
}

\begin{document}

\maketitle

\begin{abstract}
Post-training pruning reduces the inference cost of large language models
without retraining. Most existing methods prune each linear layer in isolation,
overlooking errors propagated from previously pruned layers and errors
introduced when projections involved in the same attention operation are
pruned independently. We present \emph{CoPE}, which formulates post-training pruning as a sequence of dependent sparse projections. Each projection is defined by a corrected target and two curvature matrices constructed from the model pruned so far, allowing propagated and coupled errors to be expressed within the same sparse reconstruction objective. For propagated errors, CoPE estimates the inherited output residual from paired dense and progressively pruned streams and uses it to shift the projection target before mask selection. For coupled errors, CoPE first
prunes one projection. It then uses the pruned projection to set the target and
curvature for pruning its partner against the dense pre-softmax attention logits.
Across OPT and LLaMA models, integrating CoPE into Wanda, SparseGPT, and OBR improves performance under both unstructured and semi-structured sparsity, reducing perplexity by up to 46\% while retaining practical post-training efficiency. These results extend layer-wise pruning
beyond isolated weight reconstruction by correcting errors across sequential
pruning steps and interdependent attention operations.
\end{abstract}

\begin{links}
    \link{Code}{https://github.com/lhm2002/CoPE}
\end{links}

\section{Introduction}
\label{sec:introduction}

Large language models (LLMs) achieve strong performance but incur substantial
memory and inference costs~\citep{vaswani2017attention,zhang2022opt}.
Post-training pruning reduces these costs without task-specific retraining by
imposing unstructured or semi-structured sparsity on a pretrained model. Recent
one-shot methods make this process practical through layer-wise second-order
reconstruction or activation-aware saliency
\citep{frantar2023sparsegpt,sun2024wanda,guo2025obr}. Their efficiency comes
from decomposing a Transformer into independent reconstruction problems, one
for each weight matrix.

Independent reconstruction discards two dependencies created by sequential
pruning. First, \emph{propagated error} accumulates because every preceding mask
changes the activations received by later layers. Second, \emph{coupled error}
arises when multiple linear projections are evaluated only through a composed
operation: matching their individual outputs need not preserve the output of
their composition. Both dependencies are determined by earlier pruning
decisions, yet conventional layer-wise objectives construct each new mask as if
the layer still operated in isolation.

Post-training quantization has studied related dependencies: GPTAQ and QEP align
a quantized layer along the compressed activation trajectory, while BoA derives
attention-aware curvature for individual projections
\citep{li2025gptaq,arai2026quantization,kim2025boa}. These results do not supply the
missing pruning objective. Standard weight quantization retains the dense
parameter layout and assigns a quantized value at every coordinate, whereas
pruning makes a discrete mask decision about which coordinates remain available
for compensation. Moreover, propagated alignment and coupled curvature cannot
simply be added as independent corrections. Once a sparse mask has been chosen,
it changes both the residual that the next projection must recover and the
geometry used to select the next mask. The missing piece is therefore a sparse
projection that uses the model pruned so far to determine both quantities before
choosing the next mask.

We address this gap with \emph{CoPE}, a unified error-aware sparse-projection
framework. CoPE parameterizes every pruning step by a corrected center and two
symmetric positive-definite curvature matrices. The center specifies the dense
target to be approximated, while the matrices induce the output- and input-side
metric under which a sparse approximation is chosen. Propagated-error
correction is the first special case: paired dense and compressed streams
estimate the inherited output residual, which shifts the center before mask
selection while leaving the pruning backend unchanged. Coupled-operation
correction is the second special case: CoPE first prunes one projection, then
derives both the center and curvature for its partner from the remaining error
of the composed pre-softmax logits. For Q--K pruning, this formulation yields a residual-aware, Kronecker-factored quadratic that captures the dependence of key pruning on the already-pruned query and supports both row-wise and block-coupled solvers. The same projection principle therefore
corrects errors across sequential layers and across coupled operations without
treating them as unrelated modules.

We evaluate CoPE on OPT and LLaMA models under 50--70\% unstructured sparsity
and 2:4/4:8 semi-structured sparsity. Across these settings, integrating CoPE
into SparseGPT, Wanda, and OBR consistently improves the matched backbones,
with particularly large gains in high-sparsity configurations, while retaining
one-shot post-training efficiency.

Our main contributions are:
\begin{itemize}
    \item We formulate CoPE as a unified sparse-projection framework that incorporates errors inherited from earlier pruning steps through a corrected target and two curvature matrices.
    \item We derive propagated-error correction and Q--K-coupled pruning as two special cases of this framework, showing how the corresponding targets and curvature matrices are constructed from the progressively pruned model.
    \item We validate CoPE with SparseGPT, Wanda, and OBR on OPT and LLaMA
    models across unstructured and semi-structured sparsity. Integrating CoPE into existing pruning methods consistently improves language-modeling performance with modest one-time pruning overhead and no inference-time cost. 
\end{itemize}
\section{Related Work}

\subsection{Layer-Wise Post-Training Compression}

Post-training compression reduces the cost of a pretrained model without
end-to-end retraining. Most practical methods make this problem tractable by
processing one linear layer at a time. Each layer is assigned a local target,
usually its dense output on a calibration set, and the compressed weights are
chosen to minimize the corresponding reconstruction error. This layer-wise
decomposition is shared by both post-training pruning and post-training
quantization (PTQ).

For pruning, Optimal Brain Damage and Optimal Brain Surgeon introduced
Hessian-based saliency and compensation after weight removal
\citep{lecun1989optimal,hassibi1993optimal}. Optimal Brain Compression (OBC)
later turned this principle into a practical layer-wise framework
\citep{frantar2022obc}. SparseGPT scales the same second-order reconstruction
view to large language models through a shared input Hessian and blockwise
updates, while Wanda uses activation-weight saliency to construct masks with
much lower calibration cost~\citep{frantar2023sparsegpt,sun2024wanda}. Subsequent
methods improve mask allocation, mask refinement, or restoration within this
pipeline. Examples include DSnoT and OWL
\citep{zhang2023dsnot,yin2023owl}, APT and OPTIMA
\citep{zhao2024apt,mozaffari2025optima}, MaskLLM
\citep{fang2024maskllm}, Sparsity Induction
\citep{jiang2026sparsity}, and OBR
\citep{guo2025obr}. Despite different mask constraints and solvers, these
methods primarily evaluate each layer against a locally constructed
reconstruction objective.

Layer-wise PTQ follows a closely related formulation. OBQ applies
inverse-Hessian compensation after each rounding decision, and GPTQ makes this
procedure practical for large Transformers through shared curvature and batched
Cholesky updates~\citep{frantar2022obc,frantar2023gptq}. AWQ and SmoothQuant
instead rescale channels to protect activation-salient weights or balance weight
and activation ranges~\citep{lin2024awq,xiao2023smoothquant}. Rotation- and
transformation-based methods, including QuIP\#, QuaRot, SpinQuant, and FlatQuant,
reshape weights and activations before applying a low-bit quantizer
\citep{tseng2024quipsharp,ashkboos2024quarot,liu2024spinquant,sun2024flatquant}.
Although their error models differ, these methods still obtain scalability by
reducing model compression to a sequence of layer-wise calibration problems.

\subsection{Beyond Layer-Wise Reconstruction}

A limitation of independent layer-wise compression is that the input to a later
layer changes after earlier layers have been compressed. GPTAQ addresses this
trajectory mismatch in PTQ by using inputs from the progressively quantized
model while matching the corresponding full-precision output
\citep{li2025gptaq}. QEP derives a corrected continuous target for this
asymmetric objective and scales the correction to reduce overfitting
\citep{arai2026quantization}. Recent work~\citep{li2026residual} further accounts for errors introduced
by the evolving compensated weights. These methods show that propagated error
should modify the objective of a later compression step, rather than be treated
only as an error observed after compression.

Compression errors can also arise within one Transformer block. Attention uses
several projections through composed operations, so preserving every projection
independently need not preserve the complete attention computation. BoA captures
this dependency for PTQ by replacing the usual input-only curvature with
attention-aware Kronecker factors~\citep{kim2025boa}. This makes the sensitivity
of a quantized projection depend on the other projections involved in the
attention operation. Propagated-error correction and attention-aware curvature
therefore address two distinct failures of purely layer-wise PTQ: changes
inherited from earlier layers and dependencies between coupled projections. 

These advances do not directly resolve the pruning problem. Quantization retains
a value at every weight location, whereas pruning must decide which weights are
removed and therefore unavailable for later compensation. The propagated or
coupled error must consequently influence mask selection before weights are
discarded. Existing post-training pruning has mainly improved layer-wise
saliency, sparsity allocation, or compensation under a locally defined target;
it has not systematically incorporated errors from earlier masks or coupled
projections when constructing the next sparse objective. CoPE addresses this
gap by using the pruning decisions already made to determine both the corrected
target and the curvature for the next mask. Thus, going beyond layer-wise
compression has been actively studied in PTQ, but remains insufficiently
investigated in post-training pruning.
\section{Methodology}
\label{sec:method}

\providecommand{\R}{\mathbb{R}}
\providecommand{\tr}{\operatorname{Tr}}
\providecommand{\argmin}{\operatorname*{arg\,min}}
\providecommand{\calC}{\mathcal{C}}
\providecommand{\bW}{\mathbf{W}}
\providecommand{\bX}{\mathbf{X}}
\providecommand{\bR}{\mathbf{R}}
\providecommand{\bH}{\mathbf{H}}
\providecommand{\bU}{\mathbf{U}}
\providecommand{\bB}{\mathbf{B}}
\providecommand{\bD}{\mathbf{D}}
\providecommand{\bE}{\mathbf{E}}
\providecommand{\bI}{\mathbf{I}}
\providecommand{\bA}{\mathbf{A}}
\providecommand{\bL}{\mathbf{L}}
\providecommand{\bQ}{\mathbf{Q}}
\providecommand{\bK}{\mathbf{K}}
\providecommand{\bG}{\mathbf{G}}
\providecommand{\bS}{\mathbf{S}}

CoPE uses the model pruned so far to construct the objective for the next
pruning decision. It represents both propagated and coupled errors through one
sparse projection specified by a corrected target $\bU$ and left and right
curvature matrices $(\bH_L,\bH_R)$. The propagated-error case changes the
target while remaining row-separable; the Q--K case fixes the pruned query and
uses its remaining logit error to determine both the key target and cross-row
curvature. We first define this common projection, then derive the two cases and
their compatible row-wise or block-coupled solvers. Proof sketches accompany
the propositions, with complete derivations in the appendix.

\subsection{Unified Pruning Objective}
\label{subsec:shared_primitive}

Both error-correction problems derived below reduce to the same sparse
projection after completing the square. Let $\calC_{\rho}$ contain matrices
satisfying the required unstructured or $N{:}M$ sparsity. Given a corrected
dense target $\bU\in\R^{m\times d}$ and symmetric positive-definite curvature
matrices $\bH_L\in\R^{m\times m}$ and $\bH_R\in\R^{d\times d}$, CoPE solves
\begin{equation}
\begin{aligned}
\Pi_{\calC_{\rho}}(\bU;\bH_L,\bH_R)
={}&\argmin_{\widehat{\bW}\in\calC_{\rho}}\\
&\frac{1}{2}\tr\!\left[
\bH_L(\widehat{\bW}-\bU)\bH_R
(\widehat{\bW}-\bU)^{\top}\right].
\end{aligned}
\label{eq:metric_sparse_projection}
\end{equation}
The three arguments separate error modeling from sparse optimization. The
target $\bU$ specifies the dense weights that the sparse matrix should
approximate after correction. The two curvature matrices determine how strongly
errors are penalized along output and input directions, since the objective
equals
$\frac12\|\bH_L^{1/2}(\widehat{\bW}-\bU)\bH_R^{1/2}\|_F^2$.
Damping is used when an empirical curvature is singular so that this metric and
the required linear systems remain well defined.

When $\bH_L=\bI$, Eq.~\eqref{eq:metric_sparse_projection} separates across
output rows and can be solved by a standard layer-wise pruning backend using
the corrected target $\bU$. When $\bH_L\neq\bI$, errors in different output
rows interact, requiring either a row-wise relaxation or a block-coupled
solver. The following two subsections derive how propagated and Q--K-coupled
errors determine $(\bU,\bH_L,\bH_R)$ and which solver applies.

\subsection{Correcting Propagated Error}
\label{subsec:residual_layerwise}

Consider a linear module with dense weight $\bW\in\R^{m\times d}$. We process
modules in execution order and run the same $N$ calibration tokens through a
dense reference model and the model pruned so far. Their inputs to the current
module are $\bX_r$ and $\bX_c$, respectively. The output error inherited from
earlier masks is
\begin{equation}
\bR=\bX_r\bW^{\top}-\bX_c\bW^{\top}.
\label{eq:robr_residual}
\end{equation}
A conventional layer-wise objective reconstructs
$\bX_c\bW^{\top}$ and therefore accepts $\bR$. CoPE instead allows the current
weights to absorb a controlled fraction of this error:
\begin{equation}
\min_{\widehat{\bW}\in\calC_{\rho}}
\frac{1}{2N}
\left\|\bX_c(\widehat{\bW}-\bW)^{\top}-\alpha\bR\right\|_F^2
+\frac{\lambda}{2}\left\|\widehat{\bW}-\bW\right\|_F^2.
\label{eq:robr_asymmetric_objective}
\end{equation}
Here $\alpha\in[0,1]$ controls the correction. Setting $\alpha=0$ recovers the
usual local target, whereas $\alpha=1$ attempts to recover the complete
reference output. Intermediate values reduce over-correction when the residual
is estimated from a small calibration set or cannot be represented by the
chosen sparse mask.

\begin{proposition}[Residual-aware sparse projection]
\label{prop:residual_projection}
Define the input curvature $\bH_{\lambda}$, residual cross-term $\bB$, and
corrected target $\bU$ by
\begin{align}
\bH_{\lambda}
&=\frac{1}{N}\bX_c^{\top}\bX_c+\lambda\bI,
&\bB&=\frac{\alpha}{N}\bR^{\top}\bX_c,
\label{eq:robr_statistics}\\
\bU&=\bW+\bB\bH_{\lambda}^{-1}.
\label{eq:robr_shifted_center}
\end{align}
Then Eq.~\eqref{eq:robr_asymmetric_objective} is equivalent, up to a constant
independent of $\widehat{\bW}$, to
\begin{equation}
\widehat{\bW}^{\star}
=\Pi_{\calC_{\rho}}(\bU;\bI,\bH_{\lambda}).
\label{eq:robr_centered}
\end{equation}
\end{proposition}

\paragraph{Proof sketch.}
Let $\Delta\bW=\widehat{\bW}-\bW$. Expanding
Eq.~\eqref{eq:robr_asymmetric_objective} gives the quadratic
$\frac12\tr(\Delta\bW\bH_\lambda\Delta\bW^\top)
-\tr(\bB\Delta\bW^\top)+C$. Its unconstrained stationary point is
$\bD=\bB\bH_\lambda^{-1}$. Completing the square around $\bD$ produces
Eq.~\eqref{eq:robr_centered} with $\bU=\bW+\bD$; the sparsity constraint is
unchanged. The appendix gives the complete expansion.

Proposition~\ref{prop:residual_projection} converts propagated output error
into a shift of the pruning center. The cross-term $\bB$ maps the inherited
residual into weight coordinates, and $\bH_\lambda^{-1}$ scales this correction
by the input sensitivity: directions with larger curvature are changed more
conservatively. The coefficient $\alpha$ controls how much propagated error is
assigned to the current layer, while $\lambda$ stabilizes poorly observed
directions.

Crucially, Eq.~\eqref{eq:robr_centered} has $\bH_L=\bI$ and is therefore the
row-separable regime of the unified objective. Classical pruning backends can
solve it by replacing the dense weights with $\bU$. OBS and SparseGPT use
$\bH_\lambda^{-1}$ for saliency and compensation, OBR applies its group
restoration to $(\bU,\bH_\lambda)$, and Wanda evaluates its native score using
$\bU$ and $\bX_c$. CoPE can therefore be integrated seamlessly into existing
layer-wise pruning methods: it supplies the corrected target and curvature,
while each method retains its original mask-selection and compensation
procedure.

\subsection{Correcting Q--K Coupling}
\label{subsec:qk_coupling}

Before the softmax, query and key projections are connected directly through
matrix multiplication, with no intervening nonlinear operation. Attention
therefore depends on their composed logits, not on either projection alone.
For one head with $\bW_q,\bW_k\in\R^{r\times d}$, the dense reference logits are
\begin{equation}
\bL_r
=(\bX_r\bW_q^{\top})(\bX_r\bW_k^{\top})^{\top}.
\label{eq:qk_bilinear_operator}
\end{equation}

We first prune the query using
Proposition~\ref{prop:residual_projection}, and then fix both its sparse weights
and output:
\begin{equation}
\widehat{\bW}_q
=\Pi_{\calC_{\rho}}(\bU_q;\bI,\bH_{\lambda,q}),
\qquad
\bA_q=\bX_c\widehat{\bW}_q^{\top}.
\label{eq:qk_query_projection}
\end{equation}
Joint optimization over sparse $\bW_q$ and $\bW_k$ is bilinear and nonconvex.
Fixing the pruned query removes this bilinearity, so the remaining problem is a
quadratic in the key. The logit error left for the key is
\begin{equation}
\bR_{qk}
=\bL_r-\bA_q\bW_k\bX_c^{\top}.
\label{eq:qk_residual}
\end{equation}
We restore a controlled fraction of this error by solving
\begin{equation}
\min_{\widehat{\bW}_k\in\calC_{\rho}}
\frac{1}{2N^2}
\left\|
\bA_q(\widehat{\bW}_k-\bW_k)\bX_c^{\top}
-\alpha_{qk}\bR_{qk}
\right\|_F^2.
\label{eq:qk_restoration_objective}
\end{equation}
As with $\alpha$, choosing $\alpha_{qk}<1$ limits over-correction when the
calibration residual is noisy or the target cannot be represented at the
required sparsity. The factor $N^2$ averages the reconstruction error over the
$N\times N$ token-pair logits.

The two-sided curvature is not imposed heuristically. For
$\Delta\bW_k=\widehat{\bW}_k-\bW_k$, vectorizing the quadratic term in
Eq.~\eqref{eq:qk_restoration_objective} gives the exact undamped Hessian
\[
\left(\frac{1}{N}\bX_c^\top\bX_c\right)
\otimes
\left(\frac{1}{N}\bA_q^\top\bA_q\right).
\]
The Kronecker structure follows from multiplying the key perturbation by
$\bA_q$ on the left and $\bX_c^\top$ on the right. We damp the two factors
separately because empirical factors can be singular and a full
$(rd)\times(rd)$ solve is impractical. This damped factorization preserves the
two-sided structure while requiring only an $r\times r$ and a $d\times d$
system.

\begin{proposition}[Q--K-coupled sparse projection]
\label{prop:qk_projection}
Under the damped Kronecker approximation, define
\begin{align}
\bH_L^{qk}
&=\frac{1}{N}\bA_q^{\top}\bA_q+\lambda_L\bI,
\label{eq:qk_factors}\\
\bH_R^{qk}
&=\frac{1}{N}\bX_c^{\top}\bX_c+\lambda_R\bI,
\notag\\
\bB_{qk}
&=\frac{\alpha_{qk}}{N^2}
\bA_q^{\top}\bR_{qk}\bX_c,
\label{eq:qk_statistics}\\
\bU_k
&=\bW_k+
(\bH_L^{qk})^{-1}\bB_{qk}(\bH_R^{qk})^{-1}.
\label{eq:qk_shifted_center}
\end{align}
The key update is the unified projection
\begin{equation}
\widehat{\bW}_k^{\star}
=\Pi_{\calC_{\rho}}
(\bU_k;\bH_L^{qk},\bH_R^{qk}).
\label{eq:qk_coupled_projection}
\end{equation}
\end{proposition}

\paragraph{Proof sketch.}
Writing $\Delta\bW_k=\widehat{\bW}_k-\bW_k$ and expanding
Eq.~\eqref{eq:qk_restoration_objective} gives a two-sided quadratic
$\frac12\tr(\bH_L^{qk}\Delta\bW_k\bH_R^{qk}\Delta\bW_k^\top)
-\tr(\bB_{qk}\Delta\bW_k^\top)+C$ under the damped Kronecker
approximation. Its stationary point satisfies
$\bH_L^{qk}\bD_k\bH_R^{qk}=\bB_{qk}$. Completing the square around
$\bD_k=(\bH_L^{qk})^{-1}\bB_{qk}(\bH_R^{qk})^{-1}$ yields
Eq.~\eqref{eq:qk_coupled_projection}. The appendix provides the complete
trace expansion.

Proposition~\ref{prop:qk_projection} shows how the pruned query affects both parts of the next pruning problem. Through $\bR_{qk}$ and $\bB_{qk}$, it shifts the key center toward recovery of the dense logits. Through $\bH_L^{qk}$, it also determines how errors are shared across key rows, while $\bH_R^{qk}$ retains the usual input-channel geometry. If the remaining logit residual is zero, the center shift vanishes, but the query-dependent curvature still measures the sensitivity of key perturbations. The result therefore separates correction of the target from coupling of the error metric. 

We further extend this formulation to rotary position embeddings (RoPE) and grouped-query attention (GQA). GQA is handled by aggregating the objectives of all query heads sharing the same key head, while RoPE leads to a position-aware quadratic whose separable curvature approximation preserves the practical two-sided CoPE solver. The complete derivations are provided in the appendix.

We consider two practical solvers for
Eq.~\eqref{eq:qk_coupled_projection}: a row-wise relaxation that is directly
compatible with existing pruning backends, and a more costly block-coupled
solver that retains the left curvature.

In the first approach, we keep the coupled center $\bU_k$ from
Eq.~\eqref{eq:qk_shifted_center} but relax only the left metric in the sparse
projection by setting it to $\bI$. The resulting problem is
\begin{equation}
\widehat{\bW}_k
=\Pi_{\calC_\rho}
(\bU_k;\bI,\bH_R^{qk}).
\label{eq:qk_right_only}
\end{equation}
The left curvature still affects mask selection through
$\bU_k=\bW_k+(\bH_L^{qk})^{-1}\bB_{qk}(\bH_R^{qk})^{-1}$; only its cross-row
interactions are omitted from the subsequent projection. The problem is thus
row-separable and has the same solver form as propagated-error correction,
while retaining a center derived from the composed Q--K logits. This
relaxation trades cross-row curvature information for direct compatibility
with existing pruning backends.

The second approach retains $\bH_L^{qk}$ more directly but avoids an exact
solver that would couple all key rows and become costly as the head dimension
grows. We partition the rows into small blocks
$\{\mathcal{I}_t\}$ and neglect curvature terms between different blocks.
This approximation interpolates between the row-wise relaxation (block size
one) and the full cross-row geometry (one block containing all rows). Within a
block, suppose row $i$ has been sparsified and let the row vector
$\boldsymbol{\delta}_i=\widehat{\mathbf{w}}_{k,i}-\mathbf{u}_{k,i}\in\R^{1\times d}$ denote its
compression error. Holding this row fixed and minimizing the block objective
over the remaining rows
$\mathcal{J}=\mathcal{I}_t\setminus\{i\}$ gives the compensation update
\begin{equation}
\bU_{k,\mathcal{J}}
\leftarrow
\bU_{k,\mathcal{J}}
-
\left(\bH_{L,\mathcal{J}\mathcal{J}}^{qk}\right)^{-1}
\bH_{L,\mathcal{J}i}^{qk}\boldsymbol{\delta}_i.
\label{eq:qk_row_compensation}
\end{equation}
Equation~\eqref{eq:qk_row_compensation} is the conditional minimizer, not an extra correction heuristic: compressing one row changes the optimal working targets of the still-uncompressed rows in the same block. Rows are then processed sequentially with the shared right curvature $\bH_R^{qk}$. The appendix derives this update, its Schur-complement cost, and the exact Kronecker fixed-mask solution. Thus, block size explicitly controls the trade-off between cross-row fidelity and cost without changing the unified Q--K objective.

\providecommand{\modeldense}[3]{\shortstack[l]{#1\\{Dense: #2/#3}}}

\begin{algorithm}[t]
\caption{CoPE pruning procedure}
\label{alg:CoPE}
\begin{algorithmic}[1]
\REQUIRE Dense model, calibration set, sparsity $\rho$, trust coefficients
$\alpha,\alpha_{qk}$.
\ENSURE Pruned model.
\FOR{each Transformer block in execution order}
    \STATE Collect the reference and progressively pruned activations
    $(\bX_r,\bX_c)$.
    \FOR{each ordinary projection and the query}
        \STATE Form $\bR,\bH_{\lambda},\bB,\bU$ and apply
        Proposition~\ref{prop:residual_projection}.
    \ENDFOR
    \STATE Fix $\widehat{\bW}_q$ and form $\bA_q$ and $\bR_{qk}$.
    \STATE Form $\bH_L^{qk},\bH_R^{qk},\bB_{qk},\bU_k$.
    \STATE Prune the key with the right-curvature or block-coupled
    solver derived from Proposition~\ref{prop:qk_projection}.
\ENDFOR
\RETURN Pruned model.
\end{algorithmic}
\end{algorithm}

\begin{table*}[!t]
\centering

\begingroup
\small
\setlength{\tabcolsep}{1.35pt}
\renewcommand{\arraystretch}{1.05}
\begin{tabular*}{\textwidth}{
  @{\extracolsep{\fill}}
  l l c
  *{10}{S[table-format=3.2,detect-weight=true,detect-family=true]}
  @{}
}
\toprule
\multirow{3}{*}{Model} & \multirow{3}{*}{Pruner} & \multirow{3}{*}{CoPE}
& \multicolumn{6}{c}{50\% sparsity}
& \multicolumn{2}{c}{60\%}
& \multicolumn{2}{c}{70\%} \\
\cmidrule(lr){4-9}\cmidrule(lr){10-11}\cmidrule(l){12-13}
& & & \multicolumn{2}{c}{Unstr.} & \multicolumn{2}{c}{2:4}
& \multicolumn{2}{c}{4:8} & \multicolumn{2}{c}{Unstr.}
& \multicolumn{2}{c}{Unstr.} \\
\cmidrule(lr){4-5}\cmidrule(lr){6-7}\cmidrule(lr){8-9}
\cmidrule(lr){10-11}\cmidrule(l){12-13}
& &
& \multicolumn{1}{c}{WT2} & \multicolumn{1}{c}{C4}
& \multicolumn{1}{c}{WT2} & \multicolumn{1}{c}{C4}
& \multicolumn{1}{c}{WT2} & \multicolumn{1}{c}{C4}
& \multicolumn{1}{c}{WT2} & \multicolumn{1}{c}{C4}
& \multicolumn{1}{c}{WT2} & \multicolumn{1}{c}{C4} \\
\midrule
\multirow{6}{*}{\modeldense{LLaMA-3.2-1B}{9.75}{14.02}}
& \multirow{2}{*}{SparseGPT} & $\times$ & 15.21 & 27.74 & 25.31 & 51.79 & 19.76 & 39.79 & 24.62 & 51.89 & 73.56 & 178.21 \\
& & $\checkmark$ & \bfseries 14.61 & \bfseries 26.38 & \bfseries 23.90 & \bfseries 49.99 & \bfseries 18.77 & \bfseries 37.89 & \bfseries 23.14 & \bfseries 49.62 & \bfseries 51.31 & \bfseries 131.20 \\
\cmidrule(lr){2-13}
& \multirow{2}{*}{Wanda} & $\times$ & 22.67 & 35.45 & 91.95 & 144.11 & 41.48 & 64.47 & 70.51 & 114.85 & 357.92 & 532.70 \\
& & $\checkmark$ & \bfseries 20.20 & \bfseries 33.33 & \bfseries 62.65 & \bfseries 108.45 & \bfseries 35.25 & \bfseries 59.79 & \bfseries 52.51 & \bfseries 93.07 & \bfseries 193.10 & \bfseries 316.34 \\
\cmidrule(lr){2-13}
& \multirow{2}{*}{OBR} & $\times$ & 15.01 & 27.60 & 22.95 & 50.31 & 18.49 & 37.20 & 24.99 & 53.51 & 55.19 & 131.77 \\
& & $\checkmark$ & \bfseries 14.44 & \bfseries 26.58 & \bfseries 21.82 & \bfseries 48.68 & \bfseries 17.67 & \bfseries 36.12 & \bfseries 22.82 & \bfseries 49.32 & \bfseries 46.85 & \bfseries 111.92 \\
\midrule
\multirow{6}{*}{\modeldense{OPT-6.7B}{10.86}{12.71}}
& \multirow{2}{*}{SparseGPT} & $\times$
& \bfseries 11.32 & 15.34 & 13.02 & 18.76 & 11.98 & 16.65
& 12.41 & 19.80 & 17.75 & 39.26 \\
& & $\checkmark$
& 11.34 & \bfseries 15.29 & \bfseries 12.85 & \bfseries 18.18
& \bfseries 11.88 & \bfseries 16.52 & \bfseries 12.33
& \bfseries 19.34 & \bfseries 17.07 & \bfseries 37.09 \\
\cmidrule(lr){2-13}

& \multirow{2}{*}{Wanda} & $\times$
& 12.04 & 16.46 & 15.85 & 21.60 & 13.65 & 17.95
& 15.00 & 22.70 & 80.51 & 143.62 \\
& & $\checkmark$
& \bfseries 11.92 & \bfseries 16.38 & \bfseries 15.40
& \bfseries 20.55 & \bfseries 13.34 & \bfseries 17.72
& \bfseries 14.64 & \bfseries 21.87 & \bfseries 44.41
& \bfseries 77.52 \\
\cmidrule(lr){2-13}

& \multirow{2}{*}{OBR} & $\times$
& 11.17 & 16.16 & 12.72 & 20.03 & 11.76 & 17.56
& 12.25 & 21.56 & 18.66 & 45.30 \\
& & $\checkmark$
& \bfseries 11.14 & \bfseries 16.06 & \bfseries 12.61
& \bfseries 19.33 & \bfseries 11.73 & \bfseries 17.32
& \bfseries 12.14 & \bfseries 20.87 & \bfseries 16.95
& \bfseries 41.67 \\
\midrule
\multirow{6}{*}{\modeldense{LLaMA-2-7B}{5.47}{7.26}}
& \multirow{2}{*}{SparseGPT} & $\times$ & 6.54 & 9.62 & 8.68 & 14.60 & 7.26 & 11.28 & 8.33 & 13.73 & 16.75 & 35.50 \\
& & $\checkmark$ & \bfseries 6.49 & \bfseries 9.59 & \bfseries 8.32 & \bfseries 14.06 & \bfseries 7.09 & \bfseries 11.08 & \bfseries 8.03 & \bfseries 13.18 & \bfseries 15.26 & \bfseries 33.94 \\
\cmidrule(lr){2-13}
& \multirow{2}{*}{Wanda} & $\times$ & 6.78 & 9.38 & 11.33 & 16.19 & 8.25 & 11.47 & 9.93 & 14.57 & 57.96 & 77.28 \\
& & $\checkmark$ & \bfseries 6.70 & \bfseries 9.35 & \bfseries 10.79  & \bfseries 15.93 & \bfseries 7.97 & \bfseries 11.26 & \bfseries 9.40 & \bfseries 14.04 & \bfseries 51.34 & \bfseries 72.40 \\
\cmidrule(lr){2-13}
& \multirow{2}{*}{OBR} & $\times$ & 6.41 & 9.55 & 8.44 & 14.83 & 7.22 & 11.52 & 8.15 & 13.92 & 16.48 & 36.14 \\
& & $\checkmark$ & \bfseries 6.37 &\bfseries 9.51 & \bfseries 8.05 & \bfseries 14.03 & \bfseries 7.06 & \bfseries 11.27 & \bfseries 7.82 & \bfseries 13.25 & \bfseries 14.78 & \bfseries 32.84 \\
\midrule
\multirow{6}{*}{\modeldense{LLaMA-3.1-8B}{6.24}{9.54}}
& \multirow{2}{*}{SparseGPT} & $\times$ & 8.27 & 14.83 & 12.22 & 25.42 & 9.78 & 18.86 & 11.66 & 23.80 & 23.30 & 61.63 \\
& & $\checkmark$ & \bfseries 8.17 & \bfseries 14.59 & \bfseries 11.67 & \bfseries 24.24 & \bfseries 9.48 & \bfseries 18.22 & \bfseries 11.09 & \bfseries 22.87 & \bfseries 21.20 & \bfseries 55.43 \\
\cmidrule(lr){2-13}
& \multirow{2}{*}{Wanda} & $\times$ & 9.30 & 15.30 & 20.25 & 35.97 & 13.03 & 22.01 & 19.53 & 35.06 & 94.51 & 171.40 \\
& & $\checkmark$ & \bfseries 8.92 & \bfseries 14.85 & \bfseries 17.98 & \bfseries 33.17 & \bfseries 11.95 & \bfseries 20.74 & \bfseries 17.20 & \bfseries 32.02 & \bfseries 73.34 & \bfseries 132.30 \\
\cmidrule(lr){2-13}
& \multirow{2}{*}{OBR} & $\times$ & 8.19 & 14.71 & 11.95 & 26.08 & 9.74 & 19.09 & 12.02 & 25.02 & 24.80 & 65.80 \\
& & $\checkmark$ & \bfseries 8.07 & \bfseries 14.46 & \bfseries 11.29 & \bfseries 24.57 & \bfseries 9.44 & \bfseries 18.91 & \bfseries 11.33 & \bfseries 23.72 & \bfseries 22.36 & \bfseries 59.22 \\
\midrule
\multirow{6}{*}{\modeldense{LLaMA-2-13B}{4.88}{6.73}}
& \multirow{2}{*}{SparseGPT} & $\times$ & 5.71 & 8.54 & 7.09 & 11.83 & 6.26 & 9.79 & 6.93 & 11.42 & 13.24 & 29.01 \\
 & & $\checkmark$ & \bfseries 5.69 & \bfseries 8.52 & \bfseries 6.89 & \bfseries 11.49 & \bfseries 6.17 &  \bfseries 9.64 & \bfseries 6.77 & \bfseries 11.14 & \bfseries 12.19 & \bfseries 27.35 \\
\cmidrule(lr){2-13}
& \multirow{2}{*}{Wanda} & $\times$ & 5.83 & 8.38 & 8.29 & 12.53 & 6.70 & 9.81 & 7.51 & 12.23 & 28.75 & 52.46 \\
& & $\checkmark$ & \bfseries 5.77 & \bfseries 8.35 & \bfseries 7.95 & \bfseries 12.18 & \bfseries 6.55 & \bfseries 9.66 & \bfseries 7.37 & \bfseries 11.44 & \bfseries 26.08 & \bfseries 50.06 \\
\cmidrule(lr){2-13}
& \multirow{2}{*}{OBR} & $\times$ & 5.61 & 8.54 & 6.87 & 11.99 & 6.14 & 9.86 & 6.75 & 11.61 & 12.38 & 27.93 \\
& & $\checkmark$ & \bfseries 5.59 & \bfseries 8.52 & \bfseries 6.69 & \bfseries 11.59 & \bfseries 6.08 & \bfseries 9.75 & \bfseries 6.60 & \bfseries 11.31 & \bfseries 11.25 & \bfseries 25.65 \\
\midrule
\multirow{6}{*}{\modeldense{LLaMA-2-70B}{3.32}{5.71}}
& \multirow{2}{*}{SparseGPT} & $\times$     & 4.10 & 6.68 & 4.98 & 8.40 & 4.49 & 7.38 & 4.89 & 8.26 & 7.83 & 15.27 \\
&  & $\checkmark$ & \bfseries 4.09 & \bfseries 6.67 & \bfseries 4.92 & \bfseries 8.25 & \bfseries 4.46 & \bfseries 7.33 & \bfseries 4.83 & \bfseries 8.10 & \bfseries 7.11 & \bfseries 13.96 \\
\cmidrule(lr){2-13}
& \multirow{2}{*}{Wanda} & $\times$     & \bfseries 4.15 & \bfseries 6.56 & 5.26 & 8.23 & 4.67 & 7.21 & 5.05 & 8.00 & 8.98 & 14.98 \\
& & $\checkmark$ & 4.16 & 6.58 & \bfseries 5.16 & \bfseries 8.08 & \bfseries 4.64 & \bfseries 7.19 & \bfseries 5.02 & \bfseries 7.93 & \bfseries 8.09 & \bfseries 13.60 \\
\cmidrule(lr){2-13}
& \multirow{2}{*}{OBR} & $\times$  & \bfseries 4.03 & 6.65 & 4.88 & 8.46 & 4.46 & 7.41 & 4.80 & 8.21 & 7.19 & 14.44 \\
& & $\checkmark$ & \bfseries 4.03 & \bfseries 6.64 & \bfseries 4.83 & \bfseries 8.28 & \bfseries 4.43 & \bfseries 7.35 & \bfseries 4.75 & \bfseries 8.09 & \bfseries 6.59 & \bfseries 13.24 \\
\bottomrule
\end{tabular*}
\endgroup

\caption{Perplexity (PPL $\downarrow$) of OPT-6.7B and LLaMA models on WikiText-2 (WT2) and C4. The 50\% block compares unstructured (Unstr.), 2:4, and 4:8 pruning at the same overall sparsity, while the 60\% and 70\% blocks use unstructured pruning. Dense WT2/C4 PPL is shown below each model name. In the CoPE column, $\times$ denotes the original pruning method and $\checkmark$ denotes the same method enhanced with CoPE. Within each matched pair, the better result is bolded.}
\label{tab:ppl_results}
\end{table*}

All linear systems are solved by damped Cholesky factorization; the displayed
inverses need not be formed explicitly. The Q--K step reuses the input-side
curvature; the block-coupled variant adds only the head-wise $r\times r$ factor
$\bH_L^{qk}$. The
$N\times N$ logit residual is also never materialized because its cross-term
factorizes into matrices already accumulated for the two curvature factors.
Algorithm~\ref{alg:CoPE} summarizes the procedure; complete proofs, cross-row
compensation, and residual factorization are in the appendix.

\section{Experiments}
\label{sec:experiments}

\subsection{Experimental Setup}
\label{subsec:experimental_setup}

\paragraph{Models and calibration data.}
We evaluate post-training pruning on representative models from the
OPT~\citep{zhang2022opt}, LLaMA 2~\citep{touvron2023llama}, and
LLaMA 3~\citep{grattafiori2024llama} families.
All methods use the same fixed WikiText-2 calibration set consisting of 128 samples, each with a sequence length of 2,048 tokens, together with an identical calibration protocol. We prune the linear projections within each Transformer block while keeping the embeddings, normalization layers, biases, and language-model head dense.

\paragraph{Evaluation metrics.}
We report perplexity (PPL) on WikiText-2 (WT2)~\citep{merity2017pointer} and C4~\citep{raffel2020t5}, where WT2 measures
in-domain performance and C4 evaluates cross-corpus generalization. We also
evaluate zero-shot accuracy using the \texttt{lm-eval} harness~\citep{gao2023lm_eval} on PIQA~\citep{bisk2020piqa}, BoolQ~\citep{clark2019boolq}, HellaSwag~\citep{zellers2019hellaswag}, ARC-easy and ARC-challenge~\citep{clark2018think}, and WinoGrande~\citep{sakaguchi2020winogrande}, and report the average accuracy
across the six tasks.

\paragraph{Pruning methods and implementation details.}
We apply CoPE to Wanda, SparseGPT, and OBR, comparing each pruning backbone
with its CoPE-enhanced counterpart. We evaluate unstructured sparsity at
50\%, 60\%, and 70\%, together with 2:4 and 4:8 semi-structured sparsity at
50\%.

Most post-training pruning methods use block-wise activation caching, so activations are not recomputed after each projection is pruned and may deviate from the actual compressed trajectory. Although true-sequential pruning avoids this mismatch, it incurs substantially higher runtime. We therefore adopt the standard non-true-sequential setting and restrict propagated-error correction to attention modules, where stale activations are less likely to distort the correction target. For coupled Q--K restoration, we omit cross-row compensation because the estimated $\bH_L^{qk}$ is unstable on large models, and instead derive the key target $\bU_k$ from the full-precision Q--K output. Unless otherwise specified, we set $\alpha_{qk}=\alpha$ to avoid an additional tuned hyperparameter and maintain a consistent protocol across models and pruning backbones. All experiments are conducted on a single compute node equipped with $8 \times$ NVIDIA H200 GPUs.

\subsection{Main Results}
\label{subsec:ppl_results}

Table~\ref{tab:ppl_results} summarizes the perplexity results on the OPT and LLaMA models. Across the
reported LLaMA and OPT settings, enabling CoPE reduces WT2 and C4 PPL in nearly all settings for
Wanda, SparseGPT, and OBR. The improvement is generally modest at 50\%
unstructured sparsity on larger models, but becomes more pronounced as the
sparsity increases or the model size decreases. This trend is expected because
sequential activation drift becomes more severe when pruning introduces larger
layer-wise reconstruction errors.

At the same 50\% overall sparsity, 2:4 and 4:8 masks are typically more
restrictive than unstructured masks because every local group must satisfy a
fixed pattern. Consequently, they often yield higher PPL, especially on smaller
models. Nevertheless, CoPE improves every matched semi-structured result in
Table~\ref{tab:ppl_results}, showing that the proposed target correction
is not tied to a particular mask structure or pruning solver.

\begin{table}[t]
\centering

\begingroup
\small
\setlength{\tabcolsep}{5.0pt}
\renewcommand{\arraystretch}{1.05}

\sisetup{
    detect-weight=true,
    detect-family=true,
    table-number-alignment=center
}

\begin{tabular}{
    @{}
    l
    l
    c
    S[table-format=2.2]
    @{}
}
\toprule
Model
& Pruner
& CoPE
& \multicolumn{1}{c}{Avg. Acc. $\uparrow$} \\
\midrule

\multirow{6}{*}{LLaMA-3.2-1B}
& \multirow{2}{*}{SparseGPT}
& $\times$
& 40.60 \\
&
& $\checkmark$
& \bfseries 41.02 \\
\cmidrule(lr){2-4}

& \multirow{2}{*}{Wanda}
& $\times$
& 36.42 \\
&
& $\checkmark$
& \bfseries 37.40 \\
\cmidrule(lr){2-4}

& \multirow{2}{*}{OBR}
& $\times$
& 39.04 \\
&
& $\checkmark$
& \bfseries 39.24 \\

\midrule

\multirow{6}{*}{OPT-6.7B}
& \multirow{2}{*}{SparseGPT}
& $\times$
& 48.70 \\
&
& $\checkmark$
& \bfseries 48.93 \\
\cmidrule(lr){2-4}

& \multirow{2}{*}{Wanda}
& $\times$
& 40.62 \\
&
& $\checkmark$
& \bfseries 42.41 \\
\cmidrule(lr){2-4}

& \multirow{2}{*}{OBR}
& $\times$
& 46.99 \\
&
& $\checkmark$
& \bfseries 47.35 \\

\midrule

\multirow{6}{*}{LLaMA-2-7B}
& \multirow{2}{*}{SparseGPT}
& $\times$
& 43.98 \\
&
& $\checkmark$
& \bfseries 44.62 \\
\cmidrule(lr){2-4}

& \multirow{2}{*}{Wanda}
& $\times$
& \bfseries 39.79 \\
&
& $\checkmark$
& 38.49 \\
\cmidrule(lr){2-4}

& \multirow{2}{*}{OBR}
& $\times$
& 46.10 \\
&
& $\checkmark$
& \bfseries 46.13 \\

\bottomrule
\end{tabular}

\endgroup

\caption{
Average zero-shot accuracy (\%) under 70\% unstructured sparsity.
The average is computed over six downstream tasks.
Bold values indicate the better result within each matched
pruner--CoPE pair.
}
\label{tab:zeroshot_avg}
\end{table}

Table~\ref{tab:zeroshot_avg} reports the average zero-shot accuracy over six \texttt{lm-eval} tasks. CoPE achieves modest improvements or comparable performance in most settings, with matched differences typically within one percentage point (up to $+1.79$ points on OPT-6.7B with Wanda, and one $1.30$-point drop on LLaMA-2-7B with Wanda). Overall, CoPE largely preserves downstream accuracy while improving perplexity, suggesting that gains in token-level likelihood do not always translate proportionally to discrete-task performance.

\subsection{Ablation Study}
\label{subsec:ablation}

We ablate CoPE's main components, trust-coefficient sensitivity, and
computational overhead.

\begin{table}[t]
\centering
\begingroup
\small
\setlength{\tabcolsep}{2.2pt}
\renewcommand{\arraystretch}{1.00}
\begin{tabular}{
    l
    c
    c
    S[table-format=2.2, detect-weight=true, detect-family=true]
    S[table-format=2.2, detect-weight=true, detect-family=true]
    S[table-format=2.2, detect-weight=true, detect-family=true]
}
\toprule
Method
& Prop.
& Q--K
& {WT2 $\downarrow$}
& {C4 $\downarrow$}
& {Avg. $\uparrow$} \\
\midrule

OBR
& $\times$
& $\times$
& 34.42
& 82.11
& 41.65 \\

+ Propagated correction
& $\checkmark$
& $\times$
& 32.46
& 79.85
& 41.91 \\

+ Coupled Q--K
& $\times$
& $\checkmark$
& 32.04
& 77.96
& 42.03 \\

+ Coupled Q--K ($\bH_L$)
& $\times$
& $\checkmark$
& 31.97
& 78.01
& 41.97 \\

Full CoPE
& $\checkmark$
& $\checkmark$
& \bfseries 30.19
& \bfseries 76.68
& \bfseries 42.26 \\

\bottomrule
\end{tabular}
\endgroup
\caption{
Component-wise ablation of CoPE on LLaMA-3.2-3B at 70\%
unstructured sparsity. ``Prop.'' denotes propagated-error correction,
and ``Q--K'' denotes coupled Q--K restoration. The
$\bH_L$ variant additionally applies compensation across correlated
output rows. Avg. is the mean accuracy over six zero-shot tasks.
}
\label{tab:component_ablation}
\end{table}

\paragraph{Contribution of individual components.}
Table~\ref{tab:component_ablation} shows that both propagated-error correction
and coupled Q--K restoration improve the OBR baseline when applied
individually. The larger gain from coupled restoration confirms the importance
of preserving interactions between the Q and K projections rather than
reconstructing them independently.

Cross-row compensation provides only marginal and inconsistent improvements,
suggesting that unrestricted propagation across output rows may introduce
additional estimation noise. Combining propagated-error correction with
coupled Q--K restoration yields the best overall result, indicating that the
two components address complementary sources of pruning error.

\paragraph{Sensitivity to the trust coefficient.}
Table~\ref{tab:alpha_ablation} shows that moderate residual correction is most
effective: $\alpha=0.2$ achieves the lowest WT2 and C4 perplexity, whereas
$\alpha=0.1$ yields the highest average zero-shot accuracy. Increasing $\alpha$
beyond 0.2 substantially degrades both metrics due to over-compensation, so we
set $\alpha=0.1$ by default for the best overall trade-off.

\begin{table}[!t]
\centering
\begingroup
\small
\renewcommand{\arraystretch}{1.00}

\begin{tabular*}{\columnwidth}{
    @{}
    l@{\hspace{3.0pt}}
    c
    @{\extracolsep{\fill}}
    S[table-format=1.1]
    S[table-format=2.2, detect-weight=true, detect-family=true]
    S[table-format=2.2, detect-weight=true, detect-family=true]
    S[table-format=2.2, detect-weight=true, detect-family=true]
    @{}
}
\toprule
Model
& Sparsity
& {$\alpha$}
& {WT2 $\downarrow$}
& {C4 $\downarrow$}
& {Avg. $\uparrow$} \\
\midrule

\multirow{4}{*}{LLaMA-2-7B}
& \multirow{4}{*}{2:4}
& 0.1 & 10.79 & 15.93 & \bfseries 56.62 \\

&
& 0.2 & \bfseries 10.46 & \bfseries 15.44 & 56.09 \\

&
& 0.3 & 11.07 & 16.66 & 54.35 \\

&
& 0.5 & 16.73 & 27.20 & 47.42 \\

\bottomrule
\end{tabular*}
\endgroup

\caption{
Sensitivity of Wanda+CoPE to $\alpha$ on LLaMA-2-7B under 2:4
sparsity. Avg. is the mean accuracy over six zero-shot tasks.
}
\label{tab:alpha_ablation}
\end{table}

\begin{table}[!t]
\centering
\begingroup
\small
\renewcommand{\arraystretch}{1.02}

\begin{tabular*}{\columnwidth}{
    @{}
    l
    @{\extracolsep{\fill}}
    c
    S[table-format=2.2]
    c
    S[table-format=1.2]
    @{}
}
\toprule
Pruner
& CoPE
& {Time (min) $\downarrow$}
& {Relative time}
& {GiB $\downarrow$} \\
\midrule

\multirow{2}{*}{SparseGPT}
& $\times$     & 4.56 & 1.00$\times$ & 6.02 \\
& $\checkmark$ & 7.73 & 1.70$\times$ & 6.02 \\
\cmidrule(lr){1-5}

\multirow{2}{*}{Wanda}
& $\times$     & 3.39 & 1.00$\times$ & 3.03 \\
& $\checkmark$ & 6.51 & 1.92$\times$ & 3.49 \\
\cmidrule(lr){1-5}

\multirow{2}{*}{OBR}
& $\times$     & 48.53 & 1.00$\times$ & 6.02 \\
& $\checkmark$ & 51.74 & 1.07$\times$ & 6.02 \\

\bottomrule
\end{tabular*}
\endgroup

\caption{
Pruning time and peak GPU memory on LLaMA-3.1-8B
under 2:4 sparsity, measured on a single NVIDIA H200 GPU.
Relative time is normalized by the corresponding pruning
backbone without CoPE. 
}
\label{tab:pruning_time}
\end{table}
\paragraph{Computational efficiency.}
Table~\ref{tab:pruning_time} shows that CoPE adds a nearly constant
absolute overhead across all three backbones---more noticeable for the faster
Wanda and SparseGPT pipelines, yet small for OBR. This overhead stems from
propagated-target construction and does not alter the underlying pruning
solver's complexity.

\subsection{Discussion and Limitations}
\label{subsec:results_discussion}

The experiments lead to three main observations. First, residual-aware target
construction is complementary to the pruning solver: CoPE consistently lowers
PPL when combined with Wanda, SparseGPT, or OBR, without changing their mask
constraints or internal compensation rules. Second, the benefit becomes more
visible under aggressive sparsity, where propagated reconstruction errors are
larger and correcting the pruning target is therefore more important. Third,
mask structure remains a major source of difficulty even at a fixed sparsity
ratio; semi-structured pruning is usually more challenging than unstructured
pruning, yet CoPE remains effective under both constraints.

The zero-shot results further show that CoPE preserves or moderately improves
average downstream accuracy in most settings, consistent with the observation
that lower perplexity does not always yield proportional gains on discrete
tasks. We therefore position CoPE as a solver-compatible module that improves
language-modeling reconstruction and perplexity robustness while preserving
downstream performance.

CoPE also inherits limitations of calibration-based post-training pruning. Its residual and curvature estimates are obtained from a finite calibration set and can lead to over-correction when the trust coefficient is too large. The Q--K objective restores pre-softmax logits and fixes the query before optimizing the key, making the procedure calibration-local and order-dependent rather than globally optimal.

\section{Conclusion}

We presented \emph{CoPE}, a unified framework that makes propagated and coupled errors part of the pruning objective rather than treating them as unavoidable consequences of layer-wise compression. CoPE corrects the target used for mask selection along the progressively pruned trajectory and, within self-attention, conditions key pruning on the realized sparse query. This formulation converts both dependencies into sparse projection problems that remain compatible with established pruning backends.

Our results reveal when this correction is most valuable. The gains are generally modest when pruning errors are small, but become substantially larger under aggressive sparsity, restrictive semi-structured masks, and smaller models, where local reconstruction errors accumulate more rapidly and the remaining weights have less capacity to compensate. These regimes are also central to memory- and compute-constrained deployment, including edge and on-device LLMs. Importantly, CoPE preserves the target sparsity and sparse inference graph without adding inference-time parameters; its cost is limited to a one-time pruning-stage overhead that is small for second-order restoration methods and moderate for faster pruning backends. CoPE therefore offers a practical way to improve existing pruning pipelines precisely in the high-compression regimes where conventional layer-wise reconstruction is least reliable.

\section*{Acknowledgments}
We are grateful to all co-authors for their dedicated contributions to this work, and we thank the anonymous reviewers for their constructive feedback, which helped improve the quality of this paper. This work is partially supported by the National Natural Science Foundation of China (Nos. U24A20333, 62472443, and 62401635), the Natural Science Foundation of Hunan Province (No. 2024JJ3032), the Noncommunicable Chronic Diseases National Science and Technology Major Project (Nos. 2023ZD0508200 and 2023ZD0508201), the Scientific Research Program of Furong Laboratory (No. 2025PT5009), and the Xiangjiang Lab Project (No. 25XJ01004).

\bibliography{main}

@inproceedings{vaswani2017attention,
  title     = {Attention Is All You Need},
  author    = {Vaswani, Ashish and Shazeer, Noam and Parmar, Niki and Uszkoreit, Jakob and Jones, Llion and Gomez, Aidan N. and Kaiser, Lukasz and Polosukhin, Illia},
  booktitle = {Advances in Neural Information Processing Systems},
  volume    = {30},
  pages     = {5998--6008},
  year      = {2017}
}

@article{zhang2022opt,
  title   = {{OPT}: Open Pre-trained Transformer Language Models},
  author  = {Zhang, Susan and Roller, Stephen and Goyal, Naman and Artetxe, Mikel and Chen, Moya and Chen, Shuohui and Dewan, Christopher and Diab, Mona and Li, Xian and Lin, Xi Victoria and Mihaylov, Todor and Ott, Myle and Shleifer, Sam and Shuster, Kurt and Simig, Daniel and Koura, Punit Singh and Sridhar, Anjali and Wang, Tianlu and Zettlemoyer, Luke},
  journal = {arXiv preprint arXiv:2205.01068},
  year    = {2022}
}

@inproceedings{lecun1989optimal,
  title     = {Optimal Brain Damage},
  author    = {LeCun, Yann and Denker, John S. and Solla, Sara A.},
  booktitle = {Advances in Neural Information Processing Systems},
  volume    = {2},
  pages     = {598--605},
  year      = {1989}
}

@inproceedings{hassibi1993optimal,
  title     = {Optimal Brain Surgeon and General Network Pruning},
  author    = {Hassibi, Babak and Stork, David G. and Wolff, Gregory J.},
  booktitle = {Proceedings of the IEEE International Conference on Neural Networks},
  volume    = {1},
  pages     = {293--299},
  year      = {1993}
}

@inproceedings{frantar2022obc,
  title     = {Optimal Brain Compression: A Framework for Accurate Post-Training Quantization and Pruning},
  author    = {Frantar, Elias and Singh, Sidak Pal and Alistarh, Dan},
  booktitle = {Advances in Neural Information Processing Systems},
  volume    = {35},
  pages     = {4475--4488},
  year      = {2022}
}

@inproceedings{frantar2023sparsegpt,
  title     = {{SparseGPT}: Massive Language Models Can Be Accurately Pruned in One-Shot},
  author    = {Frantar, Elias and Alistarh, Dan},
  booktitle = {Proceedings of the 40th International Conference on Machine Learning},
  series    = {Proceedings of Machine Learning Research},
  volume    = {202},
  pages     = {10323--10337},
  year      = {2023}
}

@inproceedings{sun2024wanda,
  title     = {A Simple and Effective Pruning Approach for Large Language Models},
  author    = {Sun, Mingjie and Liu, Zhuang and Bair, Anna and Kolter, J. Zico},
  booktitle = {International Conference on Learning Representations},
  year      = {2024}
}

@inproceedings{frantar2023gptq,
  title     = {{GPTQ}: Accurate Post-Training Quantization for Generative Pre-trained Transformers},
  author    = {Frantar, Elias and Ashkboos, Saleh and Hoefler, Torsten and Alistarh, Dan},
  booktitle = {International Conference on Learning Representations},
  year      = {2023}
}

@inproceedings{xiao2023smoothquant,
  title     = {{SmoothQuant}: Accurate and Efficient Post-Training Quantization for Large Language Models},
  author    = {Xiao, Guangxuan and Lin, Ji and Seznec, Mickael and Wu, Hao and Demouth, Julien and Han, Song},
  booktitle = {Proceedings of the 40th International Conference on Machine Learning},
  series    = {Proceedings of Machine Learning Research},
  volume    = {202},
  pages     = {38087--38099},
  year      = {2023}
}

@inproceedings{lin2024awq,
  title     = {{AWQ}: Activation-Aware Weight Quantization for On-Device {LLM} Compression and Acceleration},
  author    = {Lin, Ji and Tang, Jiaming and Tang, Haotian and Yang, Shang and Chen, Wei-Ming and Wang, Wei-Chen and Xiao, Guangxuan and Dang, Xingyu and Gan, Chuang and Han, Song},
  booktitle = {Proceedings of Machine Learning and Systems},
  volume    = {6},
  pages     = {87--100},
  year      = {2024}
}

@inproceedings{guo2025obr,
  title     = {Optimal Brain Restoration for Joint Quantization and Sparsification of {LLM}s},
  author    = {Guo, Hang and Benini, Luca and Li, Yawei},
  booktitle = {International Conference on Learning Representations},
  year      = {2026}
}

@inproceedings{merity2017pointer,
  title     = {Pointer Sentinel Mixture Models},
  author    = {Merity, Stephen and Xiong, Caiming and Bradbury, James and Socher, Richard},
  booktitle = {International Conference on Learning Representations},
  year      = {2017}
}

@inproceedings{zhang2023dsnot,
  title     = {Dynamic Sparse No Training: Training-Free Fine-tuning for Sparse {LLM}s},
  author    = {Zhang, Yuxin and Zhao, Lirui and Lin, Mingbao and Sun, Yunyun and Yao, Yiwu and Han, Xingjia and Tanner, Jared and Liu, Shiwei and Ji, Rongrong},
  booktitle = {International Conference on Learning Representations},
  year      = {2024}
}

@inproceedings{yin2023owl,
  title     = {Outlier Weighed Layerwise Sparsity ({OWL}): A Missing Secret Sauce for Pruning {LLM}s to High Sparsity},
  author    = {Yin, Lu and Wu, You and Zhang, Zhenyu and Hsieh, Cheng-Yu and Wang, Yaqing and Jia, Yiling and Li, Gen and Jaiswal, Ajay Kumar and Pechenizkiy, Mykola and Liang, Yi and Bendersky, Michael and Wang, Zhangyang and Liu, Shiwei},
  booktitle = {Proceedings of the 41st International Conference on Machine Learning},
  series    = {Proceedings of Machine Learning Research},
  volume    = {235},
  pages     = {57101--57115},
  year      = {2024}
}

@inproceedings{zhao2024apt,
  title     = {Pruning Foundation Models for High Accuracy without Retraining},
  author    = {Zhao, Pu and Sun, Fei and Shen, Xuan and Yu, Pinrui and Kong, Zhenglun and Wang, Yanzhi and Lin, Xue},
  booktitle = {Findings of the Association for Computational Linguistics: EMNLP 2024},
  pages     = {9681--9694},
  publisher = {Association for Computational Linguistics},
  year      = {2024}
}

@inproceedings{fang2024maskllm,
  title     = {{MaskLLM}: Learnable Semi-Structured Sparsity for Large Language Models},
  author    = {Fang, Gongfan and Yin, Hongxu and Muralidharan, Saurav and Heinrich, Greg and Pool, Jeff and Kautz, Jan and Molchanov, Pavlo and Wang, Xinchao},
  booktitle = {Advances in Neural Information Processing Systems},
  volume    = {37},
  pages     = {7736--7758},
  year      = {2024}
}

@article{mozaffari2025optima,
  title   = {{OPTIMA}: Optimal One-shot Pruning for {LLM}s via Quadratic Programming Reconstruction},
  author  = {Mozaffari, Mohammad and Kushnir, Samuel and Mehri Dehnavi, Maryam and Yazdanbakhsh, Amir},
  journal = {arXiv preprint arXiv:2512.13886},
  year    = {2025}
}

@inproceedings{li2025gptaq,
  title     = {{GPTAQ}: Efficient Finetuning-Free Quantization for Asymmetric Calibration},
  author    = {Li, Yuhang and Yin, Ruokai and Lee, Donghyun and Xiao, Shiting and Panda, Priyadarshini},
  booktitle = {Proceedings of the 42nd International Conference on Machine Learning},
  series    = {Proceedings of Machine Learning Research},
  volume    = {267},
  pages     = {36690--36706},
  year      = {2025}
}

@inproceedings{li2026residual,
  title     = {Rethinking Residual Errors in Compensation-based {LLM} Quantization},
  author    = {Li, Shuaiting and Deng, Juncan and Xu, Kedong and Deng, Rongtao and Gu, Hong and Jiang, Minghan and Shen, Haibin and Huang, Kejie},
  booktitle = {International Conference on Learning Representations},
  year      = {2026}
}

@inproceedings{tseng2024quipsharp,
  title     = {QuIP\#: Even Better {LLM} Quantization with Hadamard Incoherence and Lattice Codebooks},
  author    = {Tseng, Albert and Chee, Jerry and Sun, Qingyao and Kuleshov, Volodymyr and De Sa, Christopher},
  booktitle = {Proceedings of the 41st International Conference on Machine Learning},
  series    = {Proceedings of Machine Learning Research},
  volume    = {235},
  pages     = {48630--48656},
  year      = {2024}
}

@inproceedings{ashkboos2024quarot,
  title     = {{QuaRot}: Outlier-Free 4-Bit Inference in Rotated {LLM}s},
  author    = {Ashkboos, Saleh and Mohtashami, Amirkeivan and Croci, Maximilian L. and Li, Bo and Cameron, Pashmina and Jaggi, Martin and Alistarh, Dan and Hoefler, Torsten and Hensman, James},
  booktitle = {Advances in Neural Information Processing Systems},
  volume    = {37},
  pages     = {100213--100240},
  year      = {2024}
}

@inproceedings{liu2024spinquant,
  title     = {{SpinQuant}: {LLM} Quantization with Learned Rotations},
  author    = {Liu, Zechun and Zhao, Changsheng and Fedorov, Igor and Soran, Bilge and Choudhary, Dhruv and Krishnamoorthi, Raghuraman and Chandra, Vikas and Tian, Yuandong and Blankevoort, Tijmen},
  booktitle = {International Conference on Learning Representations},
  year      = {2025}
}

@inproceedings{sun2024flatquant,
  title     = {{FlatQuant}: Flatness Matters for {LLM} Quantization},
  author    = {Sun, Yuxuan and Liu, Ruikang and Bai, Haoli and Bao, Han and Zhao, Kang and Li, Yuening and Hu, Jiaxin and Yu, Xianzhi and Hou, Lu and Yuan, Chun and Jiang, Xin and Liu, Wulong and Yao, Jun},
  booktitle = {Proceedings of the 42nd International Conference on Machine Learning},
  series    = {Proceedings of Machine Learning Research},
  volume    = {267},
  pages     = {57587--57613},
  year      = {2025}
}

@inproceedings{jiang2026sparsity,
  title     = {Sparsity Induction for Accurate Post-Training Pruning of Large Language Models},
  author    = {Jiang, Minhao and Li, Zhikai and Liu, Xuewen and Zhang, Jing and Chen, Mengjuan and Gu, Qingyi},
  booktitle = {2026 IEEE International Conference on Acoustics, Speech and Signal Processing ({ICASSP})},
  pages     = {19317--19321},
  year      = {2026},
  publisher = {IEEE},
  doi       = {10.1109/ICASSP55912.2026.11461222}
}

@inproceedings{arai2026quantization,
  title     = {Quantization Error Propagation: Revisiting Layer-Wise Post-Training Quantization},
  author    = {Arai, Yamato and Ichikawa, Yuma},
  booktitle = {Advances in Neural Information Processing Systems},
  volume    = {38},
  pages     = {151916--151951},
  year      = {2025}
}

@inproceedings{kim2025boa,
  title     = {{BoA}: Attention-Aware Post-Training Quantization without Backpropagation},
  author    = {Kim, Junhan and Kim, Ho-Young and Cho, Eulrang and Lee, Chungman and Kim, Joonyoung and Jeon, Yongkweon},
  booktitle = {Proceedings of the 42nd International Conference on Machine Learning},
  series    = {Proceedings of Machine Learning Research},
  volume    = {267},
  pages     = {30132--30152},
  year      = {2025}
}

@article{raffel2020t5,
  title   = {Exploring the Limits of Transfer Learning with a Unified Text-to-Text Transformer},
  author  = {Raffel, Colin and Shazeer, Noam and Roberts, Adam and Lee, Katherine and Narang, Sharan and Matena, Michael and Zhou, Yanqi and Li, Wei and Liu, Peter J.},
  journal = {Journal of Machine Learning Research},
  volume  = {21},
  number  = {140},
  pages   = {1--67},
  year    = {2020}
}

@misc{gao2023lm_eval,
  title={{A Framework for Few-Shot Language Model Evaluation}},
  author={Gao, Leo and Tow, Jonathan and Abbasi, Baber and Biderman, Stella
          and Black, Sid and DiPofi, Anthony and Foster, Charles
          and Golding, Laurence and Hsu, Jeffrey and Le Noac'h, Alain
          and Li, Haonan and McDonell, Kyle and Muennighoff, Niklas
          and Ociepa, Chris and Phang, Jason and Reynolds, Laria
          and Schoelkopf, Hailey and Skowron, Aviya and Sutawika, Lintang
          and Tang, Eric and Thite, Anish and Wang, Ben and Wang, Kevin
          and Zou, Andy},
  publisher={Zenodo},
  version={v0.4.0},
  year={2023},
  doi={10.5281/zenodo.10256836},
  url={https://doi.org/10.5281/zenodo.10256836}
}

@inproceedings{clark2019boolq,
  title     = {{BoolQ}: Exploring the Surprising Difficulty of Natural Yes/No Questions},
  author    = {Clark, Christopher and Lee, Kenton and Chang, Ming-Wei and Kwiatkowski, Tom and Collins, Michael and Toutanova, Kristina},
  booktitle = {Proceedings of the 2019 Conference of the North American Chapter of the Association for Computational Linguistics: Human Language Technologies, Volume 1 (Long and Short Papers)},
  pages     = {2924--2936},
  year      = {2019},
  publisher = {Association for Computational Linguistics},
  doi       = {10.18653/v1/N19-1300}
}

@inproceedings{zellers2019hellaswag,
  title     = {{HellaSwag}: Can a Machine Really Finish Your Sentence?},
  author    = {Zellers, Rowan and Holtzman, Ari and Bisk, Yonatan and Farhadi, Ali and Choi, Yejin},
  booktitle = {Proceedings of the 57th Annual Meeting of the Association for Computational Linguistics},
  pages     = {4791--4800},
  year      = {2019},
  publisher = {Association for Computational Linguistics},
  doi       = {10.18653/v1/P19-1472}
}

@inproceedings{bisk2020piqa,
  title     = {{PIQA}: Reasoning about Physical Commonsense in Natural Language},
  author    = {Bisk, Yonatan and Zellers, Rowan and Le Bras, Ronan and Gao, Jianfeng and Choi, Yejin},
  booktitle = {Proceedings of the AAAI Conference on Artificial Intelligence},
  volume    = {34},
  pages     = {7432--7439},
  year      = {2020},
  doi       = {10.1609/aaai.v34i05.6239}
}

@article{clark2018think,
  title   = {Think You Have Solved Question Answering? Try {ARC}, the {AI2} Reasoning Challenge},
  author  = {Clark, Peter and Cowhey, Isaac and Etzioni, Oren and Khot, Tushar and Sabharwal, Ashish and Schoenick, Carissa and Tafjord, Oyvind},
  journal = {arXiv preprint arXiv:1803.05457},
  year    = {2018}
}

@inproceedings{sakaguchi2020winogrande,
  title     = {{WinoGrande}: An Adversarial Winograd Schema Challenge at Scale},
  author    = {Sakaguchi, Keisuke and Le Bras, Ronan and Bhagavatula, Chandra and Choi, Yejin},
  booktitle = {Proceedings of the AAAI Conference on Artificial Intelligence},
  volume    = {34},
  pages     = {8732--8740},
  year      = {2020},
  doi       = {10.1609/aaai.v34i05.6399}
}

@article{touvron2023llama,
  title   = {{Llama} 2: Open Foundation and Fine-Tuned Chat Models},
  author  = {Touvron, Hugo and Martin, Louis and Stone, Kevin and Albert, Peter and Almahairi, Amjad and Babaei, Yasmine and Bashlykov, Nikolay and Batra, Soumya and Bhargava, Prajjwal and Bhosale, Shruti and others},
  journal = {arXiv preprint arXiv:2307.09288},
  year    = {2023}
}

@article{grattafiori2024llama,
  title   = {The {Llama} 3 Herd of Models},
  author  = {Grattafiori, Aaron and Dubey, Abhimanyu and Jauhri, Abhinav and Pandey, Abhinav and Kadian, Abhishek and Al-Dahle, Ahmad and Letman, Aiesha and Mathur, Akhil and Schelten, Alan and Vaughan, Alex and others},
  journal = {arXiv preprint arXiv:2407.21783},
  year    = {2024}
}

\newpage
\appendix
\setcounter{secnumdepth}{2}

\section{Complete Proof of Residual Projection}
\label{app:robr_derivation}

Let $\Delta\bW=\widehat{\bW}-\bW$. The unconstrained part of
Eq.~\eqref{eq:robr_asymmetric_objective} is
\begin{equation}
\begin{aligned}
    \mathcal{L}(\Delta\bW)
    ={}&\frac{1}{2N}
    \|\bX_c\Delta\bW^{\top}-\alpha\bR\|_F^2
    +\frac{\lambda}{2}\|\Delta\bW\|_F^2.
\end{aligned}
\label{eq:app_robr_objective}
\end{equation}
Let $\bS_c=\bX_c^\top\bX_c$. Expanding the squared Frobenius norm and applying
cyclic invariance of the trace gives
\begin{equation}
\begin{aligned}
\mathcal{L}(\Delta\bW)
={}&\frac{1}{2N}
\tr(\Delta\bW\bS_c\Delta\bW^\top)\\
&-\frac{\alpha}{N}\tr(\bR^\top\bX_c\Delta\bW^\top)\\
&+\frac{\lambda}{2}\tr(\Delta\bW\Delta\bW^\top)
+\frac{\alpha^2}{2N}\|\bR\|_F^2.
\end{aligned}
\label{eq:app_robr_expanded_trace}
\end{equation}
Substituting the definitions in Eq.~\eqref{eq:robr_statistics} reduces this
expression to
\begin{equation}
    \mathcal{L}(\Delta\bW)
    =\frac{1}{2}\tr(\Delta\bW\bH_{\lambda}
      \Delta\bW^{\top})
     -\tr(\bB\Delta\bW^{\top})+C,
\label{eq:app_robr_expansion}
\end{equation}
where $C=\alpha^2\|\bR\|_F^2/(2N)$ is independent of $\widehat{\bW}$. Because
$\bH_\lambda$ is symmetric positive definite, the first-order stationary
condition $\Delta\bW\bH_{\lambda}=\bB$ admits the unique solution
$\bD=\bB\bH_{\lambda}^{-1}$. Since $\bD\bH_\lambda=\bB$, completing the square
in Eq.~\eqref{eq:app_robr_expansion} yields
\begin{equation}
\begin{aligned}
    \mathcal{L}(\widehat{\bW})
    ={}&\frac{1}{2}\tr\!\left[
      (\Delta\bW-\bD)\bH_{\lambda}
      (\Delta\bW-\bD)^{\top}\right]+C'\\
    ={}&\frac{1}{2}\tr\!\left[
      (\widehat{\bW}-\bU)\bH_{\lambda}
      (\widehat{\bW}-\bU)^{\top}\right]+C',
\end{aligned}
\label{eq:app_robr_completed_square}
\end{equation}
where $\bU=\bW+\bD$ and
$C'=C-\frac12\tr(\bD\bH_\lambda\bD^\top)$. This transformation changes neither
the feasible set $\calC_\rho$ nor any term that depends on the sparse mask.
Minimizing Eq.~\eqref{eq:app_robr_completed_square} over $\calC_\rho$ therefore
yields Eq.~\eqref{eq:robr_centered}, completing the proof of
Proposition~\ref{prop:residual_projection}.

\subsection{Fixed-Mask Pruning Backend}

For a fixed pruned index set $\mathcal{P}_i$ in output row $i$, let
$\mathbf{u}_i,\widehat{\mathbf{w}}_i\in\R^d$ denote the $i$-th rows of $\bU$
and $\widehat{\bW}$ written as column vectors. Introducing Lagrange multipliers
for the zero-mask constraint $\widehat{\mathbf{w}}_{i,\mathcal{P}_i}=\mathbf{0}$
and solving the resulting KKT system yields the optimal OBS/OBR-style update
\begin{equation}
    \widehat{\mathbf{w}}_i
    =\mathbf{u}_i-
    \bQ_{:,\mathcal{P}_i}
    (\bQ_{\mathcal{P}_i,\mathcal{P}_i})^{-1}
    \mathbf{u}_{i,\mathcal{P}_i},
    \label{eq:robr_compensation}
\end{equation}
where $\bQ=\bH_{\lambda}^{-1}$. The associated increase in the quadratic
objective is
\begin{equation}
    \Delta\mathcal{L}_i(\mathcal{P}_i)
    =\frac{1}{2}\mathbf{u}_{i,\mathcal{P}_i}^{\top}
      (\bQ_{\mathcal{P}_i,\mathcal{P}_i})^{-1}
      \mathbf{u}_{i,\mathcal{P}_i}.
\label{eq:app_robr_group_cost}
\end{equation}
Consequently, for $N{:}M$ semi-structured sparsity (retaining $N$ of $M$
weights within a candidate group $\mathcal{G}$ of size $M$), the exact pruned
subset of size $M-N$ is
\begin{equation}
    \mathcal{P}_i^{\star}
    =\argmin_{\substack{\mathcal{P}_i\subseteq\mathcal{G}\\
                        |\mathcal{P}_i|=M-N}}
      \mathbf{u}_{i,\mathcal{P}_i}^{\top}
      (\bQ_{\mathcal{P}_i,\mathcal{P}_i})^{-1}
      \mathbf{u}_{i,\mathcal{P}_i}.
\end{equation}
For singleton pruning ($\mathcal{P}_i=\{j\}$), this expression directly reduces
to the CoPE saliency score
\begin{equation}
    s_{ij}^{\mathrm{CoPE}}
    =\frac{u_{ij}^{2}}{2Q_{jj}}.
    \label{eq:robr_score}
\end{equation}

\subsection{Implementation Settings: Block-Wise Caching vs.\ True-Sequential Execution}
\label{app:true_sequential}

Proposition~\ref{prop:residual_projection} decouples residual-target
correction from the curvature metric and applies in principle to any pruned
linear projection in a Transformer block, including both attention and MLP
sublayers. In practice, how compressed activations $\bX_c$ are propagated
across sublayers introduces a trade-off between fidelity and calibration
runtime:
\begin{itemize}
\item \textbf{Block-wise caching (non-true-sequential, default).} To avoid
repeated forward passes inside each Transformer block, calibration activations
are cached once at the block boundary before pruning its sublayers. Under this
caching scheme, MLP inputs become stale once the preceding attention sublayer
is pruned; applying propagated residual shifts to MLP weights using stale
inputs risks biased target shifts and overcorrection. Our default
implementation therefore applies propagated residual shifts only to attention
projections, while MLP projections are still pruned by the underlying backend
without target shifts.
\item \textbf{True-sequential execution (optional).} Refreshing compressed
activations $\bX_c$ after pruning upstream submodules aligns every projection
with the true progressively pruned trajectory. Enabling true-sequential refresh can further improve perplexity at the
expense of higher calibration and pruning time.
\end{itemize}

\paragraph{Damping and trust-coefficient protocol.}
Across all models, sparsity structures, and pruning backends, curvature damping
($\lambda$, $\lambda_L$, $\lambda_R$) is set to $1\%$ of the mean diagonal of
the corresponding Hessian factor and increased multiplicatively if Cholesky
factorization fails. The shared trust coefficient is fixed to $\alpha=0.1$
without per-model tuning; while not universally per-model optimal, it provides
a robust cross-model default (see Table~\ref{tab:supp_alpha_sensitivity} in
Appendix~\ref{sec:supp_ablation_runtime}).

\section{Complete Proof of Q--K Sequential Projection and Its Solvers}
\label{app:qk_derivation}

\subsection{Proof of the Q--K Projection}

For compactness, set $\bA=\bA_q$, $\bX=\bX_c$, $\Delta=\Delta\bW_k$, and
$\bR=\bR_{qk}$. Expanding Eq.~\eqref{eq:qk_restoration_objective} gives
\begin{equation}
\begin{aligned}
    \mathcal{L}_{qk}(\Delta)
    ={}&\frac{1}{2N^2}
      \tr(\bA^{\top}\bA\Delta\bX^{\top}\bX\Delta^{\top})\\
      &-\frac{\alpha_{qk}}{N^2}
      \tr(\bA^{\top}\bR\bX\Delta^{\top})+C,
\end{aligned}
\label{eq:app_qk_expansion}
\end{equation}
where $C=\alpha_{qk}^2\|\bR\|_F^2/(2N^2)$ is independent of $\widehat{\bW}_k$.
The left quadratic factor arises from the pruned-query output $\bA$, while the
right factor arises from the compressed-stream input $\bX$. Substituting the
damped curvature factors in Eq.~\eqref{eq:qk_factors} and the residual
cross-term in Eq.~\eqref{eq:qk_statistics} yields the regularized quadratic
\begin{equation}
    \mathcal{L}_{qk}(\Delta)
    =\frac{1}{2}\tr(\bH_L^{qk}\Delta\bH_R^{qk}\Delta^{\top})
     -\tr(\bB_{qk}\Delta^{\top})+C.
\label{eq:app_qk_quadratic}
\end{equation}
Because both curvature factors are symmetric positive definite after damping,
the first-order stationary condition is the two-sided matrix equation
\begin{equation}
    \bH_L^{qk}\bD_k\bH_R^{qk}=\bB_{qk},
\label{eq:app_qk_stationary}
\end{equation}
whose unique solution is
$\bD_k=(\bH_L^{qk})^{-1}\bB_{qk}(\bH_R^{qk})^{-1}$. Using
$\bH_L^{qk}\bD_k\bH_R^{qk}=\bB_{qk}$ to complete the square gives
\begin{equation}
\begin{aligned}
\mathcal{L}_{qk}(\Delta)
={}&\frac12\tr\!\left[
\bH_L^{qk}(\Delta-\bD_k)\bH_R^{qk}
(\Delta-\bD_k)^\top\right]+C',
\end{aligned}
\label{eq:app_qk_completed_square}
\end{equation}
where $C'=C-\frac12\tr(\bH_L^{qk}\bD_k\bH_R^{qk}\bD_k^\top)$ is independent of
$\widehat{\bW}_k$. Setting $\bU_k=\bW_k+\bD_k$ gives
$\Delta-\bD_k=\widehat{\bW}_k-\bU_k$. Since this reparameterization leaves
$\calC_\rho$ unchanged, minimizing Eq.~\eqref{eq:app_qk_completed_square} over
$\calC_\rho$ proves Eq.~\eqref{eq:qk_coupled_projection} and completes the
proof of Proposition~\ref{prop:qk_projection}.

\subsection{Right-Curvature Relaxation}

The right-curvature relaxation is applied after computing the coupled center
$\bU_k$, rather than by omitting $\bH_L^{qk}$ from the original quadratic. Let
$\bE_k=\widehat{\bW}_k-\bU_k$. Replacing only the left metric in
Eq.~\eqref{eq:qk_coupled_projection} with $\bI$ yields
\begin{equation}
\mathcal{L}_{\mathrm{right}}(\bE_k)
=\frac12\tr(\bE_k\bH_R^{qk}\bE_k^\top).
\label{eq:app_qk_right_quadratic}
\end{equation}
Minimizing this objective over $\calC_\rho$ recovers
Eq.~\eqref{eq:qk_right_only}. Because the left metric is the identity, the
relaxed problem decouples across key rows. However, its target remains
$\bU_k=\bW_k+(\bH_L^{qk})^{-1}\bB_{qk}(\bH_R^{qk})^{-1}$, so both the pruned
query and the left curvature continue to guide mask selection; the relaxation
omits cross-row interactions only during the subsequent sparse solve.

\subsection{Block-Coupled Solver with Left Curvature}

To retain the cross-row geometry encoded by $\bH_L^{qk}$, let $\mathcal{I}$ be
a row block, define the submatrix $\bG=\bH_L^{qk}[\mathcal{I},\mathcal{I}]$,
and let $\bE=\widehat{\bW}_{k,\mathcal{I}}-\bU_{k,\mathcal{I}}$. The
block-restricted objective is
\begin{equation}
\mathcal{L}_{\mathcal{I}}(\bE)
=\frac12\tr(\bG\bE\bH_R^{qk}\bE^\top).
\label{eq:app_qk_block_objective}
\end{equation}
Suppose row $i\in\mathcal{I}$ is compressed first. Let
$\mathcal{J}=\mathcal{I}\setminus\{i\}$ and let the row vector
$\boldsymbol{\delta}_i=\widehat{\mathbf{w}}_{k,i}-\mathbf{u}_{k,i}\in\R^{1\times d}$
denote the compression error of row $i$. Holding row $i$ fixed while leaving
the remaining rows in $\mathcal{J}$ unconstrained, differentiating
Eq.~\eqref{eq:app_qk_block_objective} with respect to $\bE_{\mathcal{J}}$
gives
\begin{equation}
\bG_{\mathcal{J}\mathcal{J}}\bE_{\mathcal{J}}\bH_R^{qk}
+\bG_{\mathcal{J}i}\boldsymbol{\delta}_i\bH_R^{qk}
=\mathbf{0}.
\label{eq:app_qk_row_stationary}
\end{equation}
Because both $\bG_{\mathcal{J}\mathcal{J}}$ and $\bH_R^{qk}$ are nonsingular,
\begin{equation}
\bE_{\mathcal{J}}^\star
=-\bG_{\mathcal{J}\mathcal{J}}^{-1}
\bG_{\mathcal{J}i}\boldsymbol{\delta}_i,
\label{eq:app_qk_row_compensation}
\end{equation}
which yields the working-target shift in Eq.~\eqref{eq:qk_row_compensation}.
Thus, the error introduced by sparsifying row $i$ is compensated by the
remaining uncompressed rows in the same block, analogous to BoA-style cross-row
error compensation \citep{kim2025boa}.

Substituting Eq.~\eqref{eq:app_qk_row_compensation} back into
Eq.~\eqref{eq:app_qk_block_objective} yields the conditional cost
\begin{equation}
\Delta\mathcal{L}_i
=\frac{\gamma_i}{2}
\boldsymbol{\delta}_i\bH_R^{qk}\boldsymbol{\delta}_i^\top,
\qquad
\gamma_i
=g_{ii}-\bG_{i\mathcal{J}}
\bG_{\mathcal{J}\mathcal{J}}^{-1}\bG_{\mathcal{J}i}.
\label{eq:app_qk_schur_cost}
\end{equation}
The Schur-complement scalar $\gamma_i>0$ measures the portion of row $i$'s
error that cannot be absorbed by the other rows in the block. After compressing
row $i$, we update the working targets of $\mathcal{J}$ according to
Eq.~\eqref{eq:app_qk_row_compensation} and proceed iteratively on the remaining
subblock, yielding the sequential block-coupled solver described in the main
text.

For completeness, the coupled quadratic can also be solved for an arbitrary
fixed mask in vectorized form. Let $\bE_k=\widehat{\bW}_k-\bU_k$. The identity
\begin{equation}
    \tr(\bH_L^{qk}\bE_k\bH_R^{qk}\bE_k^{\top})
    =\operatorname{vec}(\bE_k)^{\top}
      (\bH_R^{qk}\otimes\bH_L^{qk})\operatorname{vec}(\bE_k)
\end{equation}
shows that the global coupled Hessian and its inverse factorize as
\begin{equation}
    \bH_{qk}=\bH_R^{qk}\otimes\bH_L^{qk},
    \qquad
    \bH_{qk}^{-1}=(\bH_R^{qk})^{-1}\otimes(\bH_L^{qk})^{-1}.
\label{eq:app_qk_kronecker}
\end{equation}
For a fixed vectorized pruned index set $\mathcal{P}$, define
$\mathbf{u}_k=\operatorname{vec}(\bU_k)$ and $\bQ_{qk}=\bH_{qk}^{-1}$. The
exact coupled restoration for $\widehat{\mathbf{w}}_k=\operatorname{vec}(\widehat{\bW}_k)$
is then
\begin{equation}
    \widehat{\mathbf{w}}_k
    =\mathbf{u}_k-
      \bQ_{qk,:,\mathcal{P}}
      (\bQ_{qk,\mathcal{P},\mathcal{P}})^{-1}
      \mathbf{u}_{k,\mathcal{P}}.
\label{eq:app_qk_fixed_mask}
\end{equation}
Although Eq.~\eqref{eq:app_qk_kronecker} avoids explicitly forming the full
Kronecker Hessian, inverting $\bQ_{qk,\mathcal{P},\mathcal{P}}$ for an entire
head can still be expensive. Restricting coupling to small row blocks preserves
local cross-row interactions while reusing the shared input-side factor
$\bH_R^{qk}$.

\subsection{Factored Residual Cross-Term}

The $N\times N$ logit residual $\bR_{qk}$ need not be materialized explicitly.
Define $\bQ_r=\bX_r\bW_q^{\top}$ and $\bK_r=\bX_r\bW_k^{\top}$. Substituting
$\bR_{qk}=\bQ_r\bK_r^{\top}-\bA_q\bW_k\bX_c^{\top}$ into
$\bA_q^{\top}\bR_{qk}\bX_c$ yields
\begin{equation}
\begin{aligned}
    \bA_q^{\top}\bR_{qk}\bX_c
    ={}&(\bA_q^{\top}\bQ_r)(\bK_r^{\top}\bX_c)\\
       &-(\bA_q^{\top}\bA_q)\bW_k
         (\bX_c^{\top}\bX_c),
\end{aligned}
\label{eq:app_qk_factored_residual}
\end{equation}
which requires only $r\times r$, $r\times d$, and $d\times d$ matrices.

\subsection{Surrogate Scope and Role of Left Curvature}
\label{app:qk_scope_hl}

Two modeling distinctions clarify the relationship between the derivation above
and the practical solver evaluated in the main text:
\begin{itemize}
\item \textbf{Unmasked pre-softmax Q--K surrogate.}
Equations~\eqref{eq:qk_restoration_objective}--\eqref{eq:qk_coupled_projection}
optimize unmasked pre-softmax Q--K logits over calibration token pairs rather
than the full causally masked softmax attention operation. This surrogate
preserves a tractable single-Kronecker factorization across calibration
sequences, whereas a sum of per-sequence causally masked softmax losses does
not generally admit a single Kronecker product.
\item \textbf{Target-level $\bH_L^{qk}$ vs.\ cross-row compensation (CR).}
In the default row-separable solver (Eq.~\eqref{eq:qk_right_only}), the left
curvature $\bH_L^{qk}$ is still used to form the pruned-query-conditioned key
target $\bU_k=\bW_k+(\bH_L^{qk})^{-1}\bB_{qk}(\bH_R^{qk})^{-1}$ prior to mask
selection, while cross-row compensation (CR, Eq.~\eqref{eq:qk_row_compensation})
is omitted during sparse projection. Empirically, enabling CR substantially reduces the local Q--K logit
reconstruction MSE, yet produces small and inconsistent changes in global
perplexity at substantially higher pruning cost
(Table~\ref{tab:supp_cr_overhead} in Appendix~\ref{sec:supp_ablation_runtime}). This
local--global mismatch motivates future loss-aware (e.g., gradient- or
Fisher-based) left curvature $\bH_L$ within the same CoPE interface.
\end{itemize}

\section{Extension to Rotary Position Embeddings and Grouped-Query Attention}
\label{app:rope_gqa}

The Q--K derivation in the main text uses single-head notation without explicit
positional transformations. We now extend the coupled Q--K objective to rotary
position embeddings (RoPE) and grouped-query attention (GQA), as used in the
evaluated LLaMA models. GQA is handled exactly by aggregating the objectives of
all query heads sharing the same key head. Under RoPE, the coupled
reconstruction remains an exact convex quadratic in the shared key weights,
whose exact Hessian is generally a sum of Kronecker products; a separable
moment approximation then recovers the two-sided CoPE projection used by the
practical solver.

\subsection{RoPE- and GQA-Aware Score Reconstruction}

Let $N$ be the number of calibration tokens, $d$ the input dimension, and $r$
the dimension of one attention head. We write column vectors
$\mathbf{x}_{r,t},\mathbf{x}_{c,t}\in\R^{d}$ for the dense-reference and
progressively compressed inputs at token position $t$, respectively, and stack
them row-wise as
\begin{equation}
\bX_r =
\begin{bmatrix}
\mathbf{x}_{r,1}^{\top}\\
\vdots\\
\mathbf{x}_{r,N}^{\top}
\end{bmatrix},
\qquad
\bX_c =
\begin{bmatrix}
\mathbf{x}_{c,1}^{\top}\\
\vdots\\
\mathbf{x}_{c,N}^{\top}
\end{bmatrix}
\in\R^{N\times d}.
\label{eq:app_input_matrices}
\end{equation}

Let $\mathbf{P}_t\in\R^{r\times r}$ denote the RoPE rotation matrix at token
position $t$. Since RoPE consists of block-diagonal two-dimensional rotations,
$\mathbf{P}_t$ is orthogonal:
\begin{equation}
\mathbf{P}_t^{\top}\mathbf{P}_t=\mathbf{P}_t\mathbf{P}_t^{\top}=\bI_r.
\label{eq:app_rope_orthogonality}
\end{equation}

Consider a single GQA key head $g$, and let
\begin{equation}
\mathcal{H}_g=\{h:\pi(h)=g\},
\qquad
M_g=|\mathcal{H}_g|,
\label{eq:app_gqa_group}
\end{equation}
where $\pi(h)$ maps query head $h$ to its associated key head. Standard
multi-head attention corresponds to the special case $M_g=1$.

For each query head $h\in\mathcal{H}_g$, let $\bW_q^h\in\R^{r\times d}$ be its
dense weight and $\widehat{\bW}_q^h\in\calC_\rho$ be the sparse query weight
already obtained by CoPE. The RoPE-transformed reference and compressed queries
at position $t$ are
\begin{equation}
\mathbf{q}_{r,t}^{h}=\mathbf{P}_t\bW_q^h \mathbf{x}_{r,t},
\qquad
\mathbf{q}_{c,t}^{h}=\mathbf{P}_t\widehat{\bW}_q^h \mathbf{x}_{c,t}.
\label{eq:app_queries}
\end{equation}
Stacking these vectors row-wise gives
\begin{equation}
\bQ_r^h =
\begin{bmatrix}
(\mathbf{q}_{r,1}^{h})^{\top}\\
\vdots\\
(\mathbf{q}_{r,N}^{h})^{\top}
\end{bmatrix},
\qquad
\bQ_c^h =
\begin{bmatrix}
(\mathbf{q}_{c,1}^{h})^{\top}\\
\vdots\\
(\mathbf{q}_{c,N}^{h})^{\top}
\end{bmatrix}
\in\R^{N\times r}.
\label{eq:app_query_matrices}
\end{equation}

Similarly, let $\bW_k^g\in\R^{r\times d}$ be the dense weight of shared key
head $g$. Its reference-stream and compressed-stream key vectors at position
$s$ are
\begin{equation}
\mathbf{k}_{r,s}^g=\mathbf{P}_s\bW_k^g \mathbf{x}_{r,s},
\qquad
\mathbf{k}_{0,s}^g=\mathbf{P}_s\bW_k^g \mathbf{x}_{c,s},
\label{eq:app_keys}
\end{equation}
which we stack row-wise into $\bK_r^g,\bK_0^g\in\R^{N\times r}$. The
dense-reference and pre-update compressed score matrices for query head $h$ are
\begin{equation}
\bL_r^{h,g}=\bQ_r^h(\bK_r^g)^{\top},
\qquad
\bL_0^{h,g}=\bQ_c^h(\bK_0^g)^{\top}.
\label{eq:app_score_matrices}
\end{equation}
The conventional $1/\sqrt{r}$ scaling factor is omitted because it multiplies
the entire objective by a positive constant and leaves the minimizer unchanged.
The logit residual remaining after fixing the sparse query head is
\begin{equation}
\bR^{h,g}=\bL_r^{h,g}-\bL_0^{h,g}.
\label{eq:app_score_residual}
\end{equation}

Let $\widehat{\bW}_k^g\in\calC_\rho$ denote the sparse key weight and define
the perturbation
\begin{equation}
\Delta^g=\widehat{\bW}_k^g-\bW_k^g.
\label{eq:app_key_perturbation}
\end{equation}
The resulting perturbation of the attention score at query position $t$ and key
position $s$ is
\begin{equation}
\left[\mathcal{J}_{h,g}(\Delta^g)\right]_{t,s}
=
(\mathbf{q}_{c,t}^{h})^{\top}\mathbf{P}_s\Delta^g \mathbf{x}_{c,s}.
\label{eq:app_linear_operator}
\end{equation}
Aggregating across all query heads in $\mathcal{H}_g$ yields the exact RoPE-
and GQA-aware restoration objective
\begin{equation}
\min_{\widehat{\bW}_k^g\in\calC_{\rho}}
\frac{1}{2M_gN^2}
\sum_{h\in\mathcal{H}_g}
\left\|
\mathcal{J}_{h,g}(\Delta^g)
-
\alpha_{qk}\bR^{h,g}
\right\|_F^2.
\label{eq:app_rope_gqa_objective}
\end{equation}

\subsection{Exact Quadratic and Sum-of-Kronecker Hessian}

\begin{proposition}[Exact RoPE--GQA quadratic and Hessian]
\label{prop:app_rope_exact}
For each key position $s$, define the position-dependent curvature
\begin{equation}
\bG_{g,s}
=
\frac{1}{M_g}
\sum_{h\in\mathcal{H}_g}
\mathbf{P}_s^{\top}(\bQ_c^h)^{\top}\bQ_c^h\mathbf{P}_s
\in\R^{r\times r},
\label{eq:app_position_curvature}
\end{equation}
and the aggregated residual cross-term
\begin{equation}
\bB_g
=
\frac{\alpha_{qk}}{M_gN^2}
\sum_{h\in\mathcal{H}_g}
\sum_{s=1}^{N}
\mathbf{P}_s^{\top}(\bQ_c^h)^{\top}
\bR^{h,g}_{:,s}\mathbf{x}_{c,s}^{\top}
\in\R^{r\times d}.
\label{eq:app_cross_term}
\end{equation}
Then the objective in Eq.~\eqref{eq:app_rope_gqa_objective} equals
\begin{align}
\mathcal{L}_g(\Delta^g)
={}&
\frac{1}{2N^2}
\sum_{s=1}^{N}
\tr
\left(
\bG_{g,s}\Delta^g
\mathbf{x}_{c,s}\mathbf{x}_{c,s}^{\top}
(\Delta^g)^{\top}
\right)
\nonumber\\
&-
\tr\left(\bB_g(\Delta^g)^{\top}\right)+C,
\label{eq:app_exact_quadratic}
\end{align}
where $C$ is independent of $\widehat{\bW}_k^g$. Under column-wise
vectorization, the exact Hessian of $\mathcal{L}_g$ is
\begin{equation}
\mathcal{H}^{\mathrm{exact}}_g
=
\frac{1}{N^2}
\sum_{s=1}^{N}
\left(\mathbf{x}_{c,s}\mathbf{x}_{c,s}^{\top}\right)\otimes \bG_{g,s}.
\label{eq:app_exact_hessian}
\end{equation}
\end{proposition}

\paragraph{Proof.}
For fixed $h$ and $s$, column $s$ of the score perturbation is
\begin{equation}
\mathcal{J}_{h,g}(\Delta^g)_{:,s}
=
\bQ_c^h\mathbf{P}_s\Delta^g \mathbf{x}_{c,s}.
\label{eq:app_score_column}
\end{equation}
Its squared Euclidean norm satisfies
\begin{align}
\left\|\bQ_c^h\mathbf{P}_s\Delta^g \mathbf{x}_{c,s}\right\|_2^2
&=
\mathbf{x}_{c,s}^{\top}(\Delta^g)^{\top}
\mathbf{P}_s^{\top}(\bQ_c^h)^{\top}\bQ_c^h\mathbf{P}_s
\Delta^g \mathbf{x}_{c,s}
\nonumber\\
&=
\tr\left(
\mathbf{P}_s^{\top}(\bQ_c^h)^{\top}\bQ_c^h\mathbf{P}_s
\Delta^g \mathbf{x}_{c,s}\mathbf{x}_{c,s}^{\top}
(\Delta^g)^{\top}
\right).
\label{eq:app_quadratic_expansion}
\end{align}
Averaging over $h\in\mathcal{H}_g$ and summing over $s=1,\dots,N$ yields the
first term of Eq.~\eqref{eq:app_exact_quadratic}. Similarly, the inner-product
cross-term is
\begin{align}
\left\langle
\bQ_c^h\mathbf{P}_s\Delta^g \mathbf{x}_{c,s},
\bR^{h,g}_{:,s}
\right\rangle
&=
(\bR^{h,g}_{:,s})^{\top}\bQ_c^h\mathbf{P}_s\Delta^g \mathbf{x}_{c,s}
\nonumber\\
&=
\tr\left(
\mathbf{P}_s^{\top}(\bQ_c^h)^{\top}\bR^{h,g}_{:,s}
\mathbf{x}_{c,s}^{\top}(\Delta^g)^{\top}
\right).
\label{eq:app_cross_expansion}
\end{align}
Summing over $h$ and $s$ with factor $\alpha_{qk}/(M_gN^2)$ yields
$\tr(\bB_g(\Delta^g)^{\top})$. Finally, applying the vectorization identity
\begin{equation}
\tr(\bA\Delta \mathbf{C}\Delta^{\top})
=
\operatorname{vec}(\Delta)^{\top}
(\mathbf{C}^{\top}\otimes \bA)\operatorname{vec}(\Delta)
\label{eq:app_vec_identity}
\end{equation}
to each summand in Eq.~\eqref{eq:app_exact_quadratic} yields
Eq.~\eqref{eq:app_exact_hessian}, completing the proof.

\paragraph{Convexity and normal equations.}
For any $\mathbf{Z}\in\R^{r\times d}$,
\begin{align}
\operatorname{vec}(\mathbf{Z})^{\top}
\mathcal{H}^{\mathrm{exact}}_g
\operatorname{vec}(\mathbf{Z})
&=
\frac{1}{M_gN^2}
\sum_{h\in\mathcal{H}_g}
\sum_{s=1}^{N}
\left\|\bQ_c^h\mathbf{P}_s\mathbf{Z}\mathbf{x}_{c,s}\right\|_2^2
\geq 0.
\label{eq:app_psd}
\end{align}
Hence, once the sparse query heads are fixed, the RoPE--GQA objective remains
a convex quadratic in the shared key weight. Defining the exact linear
curvature operator
\begin{equation}
\mathscr{H}_g[\mathbf{Z}]
=
\frac{1}{N^2}
\sum_{s=1}^{N}
\bG_{g,s}\mathbf{Z}\mathbf{x}_{c,s}\mathbf{x}_{c,s}^{\top},
\label{eq:app_curvature_operator}
\end{equation}
the unconstrained optimum $\bD_g^{\mathrm{exact}}$ satisfies
\begin{equation}
\mathscr{H}_g[\bD_g^{\mathrm{exact}}]=\bB_g.
\label{eq:app_exact_normal_equation}
\end{equation}
With isotropic damping $\lambda>0$, the unique damped solution satisfies
\begin{equation}
\mathscr{H}_g[\bD_g^{\mathrm{exact}}]
+\lambda \bD_g^{\mathrm{exact}}
=
\bB_g.
\label{eq:app_damped_normal_equation}
\end{equation}

Equation~\eqref{eq:app_exact_hessian} also explains why RoPE does not generally
preserve a single Kronecker product: $\bG_{g,s}$ depends explicitly on key
position $s$ because the relative rotation $\mathbf{P}_t^{\top}\mathbf{P}_s$
cannot be factored out across distinct query--key position pairs. The exact
Hessian is therefore a sum of Kronecker products.

\subsection{Separable CoPE Approximation}

To retain the practical two-sided CoPE solver, we decouple the
position-dependent input and output moments by defining
\begin{equation}
\bH_{R,g}^{\mathrm{rope}}
=
\frac{1}{N}\bX_c^{\top}\bX_c+\lambda_R\bI_d,
\label{eq:app_right_curvature}
\end{equation}
and
\begin{align}
\bH_{L,g}^{\mathrm{rope}}
&=
\frac{1}{N^2}\sum_{s=1}^{N}\bG_{g,s}+\lambda_L\bI_r
\nonumber\\
&=
\frac{1}{M_gN^2}
\sum_{h\in\mathcal{H}_g}
\sum_{s=1}^{N}
\mathbf{P}_s^{\top}(\bQ_c^h)^{\top}\bQ_c^h\mathbf{P}_s
+\lambda_L\bI_r.
\label{eq:app_left_curvature}
\end{align}
Approximating the exact curvature by the single Kronecker product
\begin{equation}
\mathcal{H}^{\mathrm{exact}}_g
\approx
\bH_{R,g}^{\mathrm{rope}}\otimes \bH_{L,g}^{\mathrm{rope}}
\label{eq:app_kronecker_approximation}
\end{equation}
yields the separable quadratic objective
\begin{align}
\widetilde{\mathcal{L}}_g(\Delta^g)
={}&
\frac{1}{2}
\tr\left(
\bH_{L,g}^{\mathrm{rope}}\Delta^g
\bH_{R,g}^{\mathrm{rope}}(\Delta^g)^{\top}
\right)
\nonumber\\
&-
\tr\left(\bB_g(\Delta^g)^{\top}\right)+C.
\label{eq:app_separable_objective}
\end{align}
Notably, in Eq.~\eqref{eq:app_separable_objective} only the quadratic
curvature is factorized while the residual cross-term $\bB_g$ remains exact
with respect to both RoPE and GQA; we next describe the exact factored
evaluation of $\bB_g$ and the faster covariance-factorized approximation
$\widetilde{\bB}_g$ used in our default implementation.

\begin{proposition}[Separable RoPE--GQA sparse projection]
\label{prop:app_rope_separable}
Assume that $\bH_{L,g}^{\mathrm{rope}}$ and $\bH_{R,g}^{\mathrm{rope}}$ are
symmetric positive definite after damping, and define
\begin{equation}
\bD_g
=
\left(\bH_{L,g}^{\mathrm{rope}}\right)^{-1}
\bB_g
\left(\bH_{R,g}^{\mathrm{rope}}\right)^{-1},
\qquad
\bU_k^g=\bW_k^g+\bD_g.
\label{eq:app_corrected_target}
\end{equation}
Then minimizing Eq.~\eqref{eq:app_separable_objective} over $\calC_{\rho}$ is
equivalent, up to a constant independent of $\widehat{\bW}_k^g$, to the unified
sparse projection
\begin{align}
\widehat{\bW}_k^{g,\star}
=
\argmin_{\widehat{\bW}_k^g\in\calC_{\rho}}
\frac{1}{2}
\tr\Big[
&\bH_{L,g}^{\mathrm{rope}}
(\widehat{\bW}_k^g-\bU_k^g)
\nonumber\\
&\cdot
\bH_{R,g}^{\mathrm{rope}}
(\widehat{\bW}_k^g-\bU_k^g)^{\top}
\Big].
\label{eq:app_sparse_projection}
\end{align}
\end{proposition}

\paragraph{Proof.}
The first-order stationary condition of Eq.~\eqref{eq:app_separable_objective}
is
\begin{equation}
\bH_{L,g}^{\mathrm{rope}}
\bD_g
\bH_{R,g}^{\mathrm{rope}}
=
\bB_g.
\label{eq:app_stationary_condition}
\end{equation}
Completing the square around $\bD_g$ gives
\begin{align}
\widetilde{\mathcal{L}}_g(\Delta^g)
={}&
\frac{1}{2}
\tr\Big[
\bH_{L,g}^{\mathrm{rope}}
(\Delta^g-\bD_g)
\bH_{R,g}^{\mathrm{rope}}
(\Delta^g-\bD_g)^{\top}
\Big]
+C'
\nonumber\\
={}&
\frac{1}{2}
\tr\Big[
\bH_{L,g}^{\mathrm{rope}}
(\widehat{\bW}_k^g-\bU_k^g)
\bH_{R,g}^{\mathrm{rope}}
(\widehat{\bW}_k^g-\bU_k^g)^{\top}
\Big]
+C',
\label{eq:app_complete_square}
\end{align}
where $C'=C-\frac12\tr(\bH_{L,g}^{\mathrm{rope}}\bD_g\bH_{R,g}^{\mathrm{rope}}\bD_g^{\top})$
is independent of $\widehat{\bW}_k^g$. Minimizing over $\calC_{\rho}$ proves
Eq.~\eqref{eq:app_sparse_projection}.

\paragraph{Exactness in special cases.}
The factorization in Eq.~\eqref{eq:app_kronecker_approximation} becomes exact
(up to damping) whenever $\bG_{g,s}$ is independent of $s$. This occurs in the
no-RoPE case ($\mathbf{P}_s=\bI_r$), for any position-independent orthogonal
transformation, or when the aggregated query covariance is rotationally
invariant. In particular, without RoPE,
\begin{align}
\mathcal{H}^{\mathrm{exact}}_g
=
\left(\frac{1}{N}\bX_c^{\top}\bX_c\right)
\otimes
\left(
\frac{1}{M_gN}
\sum_{h\in\mathcal{H}_g}
(\bQ_c^h)^{\top}\bQ_c^h
\right),
\label{eq:app_no_rope_exact}
\end{align}
which directly recovers the Kronecker curvature in the main text when $M_g=1$.

\subsection{Factored RoPE--GQA Residual Cross-Term}

As in the single-head case, the $N\times N$ residual matrix $\bR^{h,g}$ need
not be materialized. Define the $r\times r$ query moment matrices
\begin{equation}
\bS_{cr}^h=(\bQ_c^h)^{\top}\bQ_r^h,
\qquad
\bS_{cc}^h=(\bQ_c^h)^{\top}\bQ_c^h.
\label{eq:app_query_moments}
\end{equation}

\begin{proposition}[Factored RoPE--GQA residual cross-term]
\label{prop:app_rope_factored}
The residual cross-term in Eq.~\eqref{eq:app_cross_term} can be computed
without forming $\bR^{h,g}$ as
\begin{equation}
\bB_g
=
\frac{\alpha_{qk}}{M_gN^2}
\sum_{h\in\mathcal{H}_g}
\sum_{s=1}^{N}
\mathbf{P}_s^{\top}
\left(
\bS_{cr}^h \mathbf{k}_{r,s}^g
-
\bS_{cc}^h \mathbf{k}_{0,s}^g
\right)
\mathbf{x}_{c,s}^{\top}.
\label{eq:app_factored_cross_term}
\end{equation}
\end{proposition}

\paragraph{Proof.}
Column $s$ of the logit residual is
\begin{equation}
\bR^{h,g}_{:,s}
=
\bQ_r^h \mathbf{k}_{r,s}^g-\bQ_c^h \mathbf{k}_{0,s}^g.
\label{eq:app_residual_column}
\end{equation}
Left-multiplying by $(\bQ_c^h)^{\top}$ gives
\begin{align}
(\bQ_c^h)^{\top}\bR^{h,g}_{:,s}
&=
(\bQ_c^h)^{\top}\bQ_r^h \mathbf{k}_{r,s}^g
-
(\bQ_c^h)^{\top}\bQ_c^h \mathbf{k}_{0,s}^g
\nonumber\\
&=
\bS_{cr}^h \mathbf{k}_{r,s}^g-\bS_{cc}^h \mathbf{k}_{0,s}^g.
\label{eq:app_residual_factorization}
\end{align}
Substituting Eq.~\eqref{eq:app_residual_factorization} into
Eq.~\eqref{eq:app_cross_term} yields Eq.~\eqref{eq:app_factored_cross_term}.

Consequently, the implementation requires only $r\times r$ query moments,
per-token key vectors, and rank-one updates to an $r\times d$ accumulator,
completely avoiding storage of any $N\times N$ attention score matrix.

\paragraph{Practical factored cross-term $\widetilde{\bB}_g$.}
Curvature statistics in our implementation are collected from RoPE-rotated
queries and keys. To avoid accumulating per-token outer products across all
$s=1,\dots,N$ in Eq.~\eqref{eq:app_factored_cross_term}, our default solver
constructs a fast factored surrogate $\widetilde{\bB}_g$ from global input
covariances and averaged rotary conjugations, replacing the empirical mean of
rotary--activation products with the product of their means (neglecting
position-wise covariance between rotary rotations and key inputs). All
main-table results use this factored $\widetilde{\bB}_g$, which trades a small
perplexity gap against exact token-wise $\bB_g$ for substantially faster
pruning (Table~\ref{tab:supp_exact_rope} in Appendix~\ref{sec:supp_ablation_runtime}).

\subsection{Compatibility with the Practical Solvers}

In the unified projection notation of Eq.~\eqref{eq:metric_sparse_projection},
the full RoPE--GQA-aware projection is
\begin{equation}
\widehat{\bW}_k^{g,\star}
=
\Pi_{\calC_{\rho}}
\left(
\bU_k^g;
\bH_{L,g}^{\mathrm{rope}},
\bH_{R,g}^{\mathrm{rope}}
\right).
\label{eq:app_full_projection}
\end{equation}
For the row-separable solver used in the main experiments, CoPE retains the
RoPE--GQA-corrected center $\bU_k^g$ while relaxing the left metric to the
identity:
\begin{equation}
\widehat{\bW}_k^{g,\star}
=
\Pi_{\calC_{\rho}}
\left(
\bU_k^g;
\bI_r,
\bH_{R,g}^{\mathrm{rope}}
\right).
\label{eq:app_rowwise_projection}
\end{equation}
Thus, both RoPE and all query heads sharing key head $g$ continue to guide mask
selection through $\bU_k^g$ even when cross-row compensation is omitted.

When the block-coupled solver is enabled, the conditional cross-row update
retains the exact same form as Eq.~\eqref{eq:qk_row_compensation}:
\begin{equation}
\bU_{k,\mathcal{J}}^g
\leftarrow
\bU_{k,\mathcal{J}}^g
-
\left(\bH_{L,g}^{\mathrm{rope}}[\mathcal{J},\mathcal{J}]\right)^{-1}
\bH_{L,g}^{\mathrm{rope}}[\mathcal{J},i]\boldsymbol{\delta}_i.
\label{eq:app_cross_row_update}
\end{equation}

In summary, fixing the sparse query projections leaves a convex quadratic
problem in the shared key weight. GQA is handled exactly by aggregating the
objectives of all query heads associated with each key head, while RoPE makes
the exact curvature position-dependent and produces the sum-of-Kronecker
Hessian in Eq.~\eqref{eq:app_exact_hessian}. The separable derivation in Eq.~\eqref{eq:app_separable_objective} preserves
the exact RoPE--GQA residual cross-term $\bB_g$ alongside the Kronecker
approximation in Eq.~\eqref{eq:app_kronecker_approximation}, while the
default fast implementation further replaces $\bB_g$ with the
covariance-factorized surrogate $\widetilde{\bB}_g$ to avoid token-wise
accumulation.

\section{Additional Ablation and Runtime Analyses}
\label{sec:supp_ablation_runtime}

\subsection{Cross-Row Compensation Overhead on Larger Models}
\label{sec:supp_cr_overhead}

Table~\ref{tab:supp_cr_overhead} evaluates the runtime overhead and perplexity
impact of enabling cross-row compensation (CR) via $\bH_L^{qk}$ on LLaMA-3.1-8B
and LLaMA-2-13B under SparseGPT 2:4 sparsity (measured on a single NVIDIA H200
GPU). While CR yields slight or mixed perplexity changes (e.g., on LLaMA-3.1-8B,
CoPE+CR improves WT2 from 11.67 to 11.63 but slightly degrades C4 from 24.24 to
24.38; on LLaMA-2-13B, both WT2 and C4 remain unchanged at 6.89 and 11.49), it
increases pruning time by roughly $5.6\times$--$8.0\times$ for CoPE (from
7.73 to 43.44~min on 8B and from 8.66 to 68.95~min on 13B). These results
support omitting CR in our default row-separable solver.

\begin{table}[t]
\centering
\begingroup
\footnotesize
\setlength{\tabcolsep}{2.5pt}
\renewcommand{\arraystretch}{1.02}
\begin{tabular*}{\columnwidth}{
    @{}
    l
    l
    @{\extracolsep{\fill}}
    S[table-format=2.2, detect-weight=true, detect-family=true]
    S[table-format=2.2, detect-weight=true, detect-family=true]
    S[table-format=2.2, detect-weight=true, detect-family=true]
    @{}
}
\toprule
Model & Variant & {WT2 $\downarrow$} & {C4 $\downarrow$} & {Time (min) $\downarrow$} \\
\midrule
\multirow{4}{*}{LLaMA-3.1-8B}
& SparseGPT     & 12.22 & 25.42 & \bfseries 4.56 \\
& SparseGPT+CR  & 12.09 & 25.08 & 42.47 \\
& +CoPE         & 11.67 & \bfseries 24.24 & 7.73 \\
& +CoPE+CR      & \bfseries 11.63 & 24.38 & 43.44 \\
\midrule
\multirow{4}{*}{LLaMA-2-13B}
& SparseGPT     & 7.09 & 11.83 & \bfseries 6.38 \\
& SparseGPT+CR  & 7.08 & 11.80 & 67.41 \\
& +CoPE         & \bfseries 6.89 & \bfseries 11.49 & 8.66 \\
& +CoPE+CR      & \bfseries 6.89 & \bfseries 11.49 & 68.95 \\
\bottomrule
\end{tabular*}
\endgroup
\caption{
Effect of cross-row compensation (CR) on perplexity and pruning runtime on
LLaMA-3.1-8B and LLaMA-2-13B under SparseGPT 2:4 sparsity (NVIDIA H200).
Within each model block, the best result in each column is bolded.
}
\label{tab:supp_cr_overhead}
\end{table}

\subsection{Exact vs.\ Separable RoPE Cross-Term}
\label{sec:supp_exact_rope}

In the practical RoPE--GQA solver, CoPE approximates the position-dependent
product of rotary and activation moments via $\widetilde{\bB}_g$ to avoid
per-token accumulation. Table~\ref{tab:supp_exact_rope} compares this default
formulation against using the exact residual cross-term $\bB_g$ from
Eq.~\eqref{eq:app_cross_term} on LLaMA-2-7B under Wanda 2:4 sparsity. Computing
exact $\bB_g$ improves perplexity from 10.79/15.93 to 10.57/15.65 (WT2/C4), but
more than doubles pruning runtime from 4.43~min to 10.10~min. The default
approximation thus preserves practical post-training efficiency with a modest
accuracy trade-off.

\begin{table}[t]
\centering
\begingroup
\footnotesize
\setlength{\tabcolsep}{3.5pt}
\renewcommand{\arraystretch}{1.02}
\begin{tabular*}{\columnwidth}{
    @{}
    l
    @{\extracolsep{\fill}}
    S[table-format=2.2, detect-weight=true, detect-family=true]
    S[table-format=2.2, detect-weight=true, detect-family=true]
    S[table-format=2.2, detect-weight=true, detect-family=true]
    @{}
}
\toprule
Variant & {WT2 $\downarrow$} & {C4 $\downarrow$} & {Time (min) $\downarrow$} \\
\midrule
+CoPE (default, $\widetilde{\bB}_g$) & 10.79 & 15.93 & \bfseries 4.43 \\
+CoPE (exact $\bB_g$)                & \bfseries 10.57 & \bfseries 15.65 & 10.10 \\
\bottomrule
\end{tabular*}
\endgroup
\caption{
Comparison between the default factored RoPE cross-term $\widetilde{\bB}_g$ and
the exact cross-term $\bB_g$ on LLaMA-2-7B under Wanda 2:4 sparsity. Bold
values indicate the better result in each column.
}
\label{tab:supp_exact_rope}
\end{table}

\subsection{Additional Trust-Coefficient Sensitivity}
\label{sec:supp_alpha_sensitivity}

Complementing the Wanda ablation in Table~\ref{tab:alpha_ablation},
Table~\ref{tab:supp_alpha_sensitivity} evaluates sensitivity to the trust
coefficient $\alpha$ on LLaMA-3.2-3B and LLaMA-3.1-8B under SparseGPT 2:4
sparsity (128 WikiText-2 calibration samples). While the per-model optimum
varies slightly ($\alpha=0.1$ is best on LLaMA-3.2-3B at 15.13/30.60, whereas
$\alpha=0.3$ reaches 11.14/23.43 on LLaMA-3.1-8B), larger values such as
$\alpha=0.5$ consistently degrade perplexity due to over-compensation. Thus,
setting $\alpha=0.1$ by default provides a robust cross-model choice without
per-model hyperparameter tuning.

\begin{table}[t]
\centering
\begingroup
\footnotesize
\setlength{\tabcolsep}{2.0pt}
\renewcommand{\arraystretch}{1.02}
\begin{tabular*}{\columnwidth}{
    @{}
    l
    c
    @{\extracolsep{\fill}}
    S[table-format=2.2, detect-weight=true, detect-family=true]
    S[table-format=2.2, detect-weight=true, detect-family=true]
    S[table-format=2.2, detect-weight=true, detect-family=true]
    S[table-format=2.2, detect-weight=true, detect-family=true]
    @{}
}
\toprule
Model & Metric & {$\alpha=0.1$} & {$\alpha=0.2$} & {$\alpha=0.3$} & {$\alpha=0.5$} \\
\midrule
\multirow{2}{*}{LLaMA-3.2-3B}
& WT2 $\downarrow$ & \bfseries 15.13 & 15.20 & 15.54 & 17.11 \\
& C4 $\downarrow$  & \bfseries 30.60 & 30.81 & 31.23 & 36.07 \\
\midrule
\multirow{2}{*}{LLaMA-3.1-8B}
& WT2 $\downarrow$ & 11.67 & 11.32 & \bfseries 11.14 & 11.81 \\
& C4 $\downarrow$  & 24.24 & 23.80 & \bfseries 23.43 & 24.45 \\
\bottomrule
\end{tabular*}
\endgroup
\caption{
Additional sensitivity to $\alpha$ under SparseGPT 2:4 sparsity (128 WikiText-2
calibration samples). Bold values indicate the lowest perplexity per row.
}
\label{tab:supp_alpha_sensitivity}
\end{table}

\section{Additional Perplexity and Downstream Results}
\label{sec:supp_additional_results}

This section complements the main experiments with perplexity results on the
remaining OPT models and task-level zero-shot accuracies. All evaluations
follow the same paired protocol as in the main text: for each pruning backbone,
$\times$ denotes the original method and $\checkmark$ denotes the same method
augmented with CoPE, isolating the effect of our plug-and-play correction from
differences across pruning algorithms.

\subsection{Additional Perplexity Results on OPT}
\label{sec:supp_opt_ppl}

\begin{table*}[t]
\centering
{\small
\setlength{\tabcolsep}{1.35pt}
\renewcommand{\arraystretch}{1.00}
\begin{tabular*}{\textwidth}{@{\extracolsep{\fill}}llc*{10}{r}@{}}
\toprule
\multirow{3}{*}{Model} & \multirow{3}{*}{Pruner} & \multirow{3}{*}{CoPE}
& \multicolumn{6}{c}{50\% sparsity}
& \multicolumn{2}{c}{60\%}
& \multicolumn{2}{c}{70\%} \\
\cmidrule(lr){4-9}\cmidrule(lr){10-11}\cmidrule(l){12-13}
& & & \multicolumn{2}{c}{Unstr.} & \multicolumn{2}{c}{2:4}
& \multicolumn{2}{c}{4:8} & \multicolumn{2}{c}{Unstr.}
& \multicolumn{2}{c}{Unstr.} \\
\cmidrule(lr){4-5}\cmidrule(lr){6-7}\cmidrule(lr){8-9}
\cmidrule(lr){10-11}\cmidrule(l){12-13}
& & & WT2 & C4 & WT2 & C4 & WT2 & C4 & WT2 & C4 & WT2 & C4 \\
\midrule
\multirow{6}{*}{\modeldense{OPT-125M}{27.65}{26.56}}
& \multirow{2}{*}{SparseGPT} & $\times$ & 33.28 & 36.65 & 44.77 & 56.08 & 38.42 & 44.60 & 45.80 & 58.28 & 104.25 & 170.78 \\
& & $\checkmark$ & \textbf{32.62} & \textbf{35.75} & \textbf{43.03} & \textbf{52.98} & \textbf{37.07} & \textbf{42.38} & \textbf{42.67} & \textbf{53.13} & \textbf{85.07} & \textbf{130.49} \\
\cmidrule(lr){2-13}
& \multirow{2}{*}{Wanda} & $\times$ & 37.16 & 37.36 & 71.26 & 69.38 & 49.77 & 50.16 & 66.30 & 72.87 & 287.19 & 289.00 \\
& & $\checkmark$ & \textbf{36.39} & \textbf{36.89} & \textbf{63.72} & \textbf{64.52} & \textbf{46.06} & \textbf{47.69} & \textbf{58.68} & \textbf{67.64} & \textbf{216.81} & \textbf{245.59}  \\
\cmidrule(lr){2-13}
& \multirow{2}{*}{OBR} & $\times$ & 31.73 & 35.43 & 41.35 & 58.79 & 35.68 & 43.61 & 41.72 & 58.31 & 82.84 & 171.41 \\
& & $\checkmark$ & \textbf{31.60} & \textbf{34.95} & \textbf{40.07} & \textbf{53.67} & \textbf{35.40} & \textbf{42.38} & \textbf{40.47} & \textbf{54.81} & \textbf{76.26} & \textbf{153.09} \\
\midrule
\multirow{6}{*}{\modeldense{OPT-350M}{22.00}{22.59}}
& \multirow{2}{*}{SparseGPT} & $\times$ & 28.89 & 32.17 & 41.66 & 53.05 & 33.92 & 40.30 & 39.26 & 49.88 & 82.93 & 123.03 \\
& & $\checkmark$ & \textbf{27.68} & \textbf{31.39} & \textbf{38.58} & \textbf{48.49} & \textbf{32.13} & \textbf{37.68} & \textbf{38.07} & \textbf{46.72} & \textbf{74.82} & \textbf{112.45} \\
\cmidrule(lr){2-13}
& \multirow{2}{*}{Wanda} & $\times$ & 35.21 & 38.01 & 102.03 & 102.63 & 57.20 & 58.99 & 80.53 & 88.14 & 568.10 & 446.28 \\
& & $\checkmark$ & \textbf{33.47} & \textbf{37.06} & \textbf{85.06} & \textbf{90.50} & \textbf{50.98} & \textbf{54.38} & \textbf{71.32} & \textbf{79.93} & \textbf{394.50} & \textbf{347.96} \\
\cmidrule(lr){2-13}
& \multirow{2}{*}{OBR} & $\times$ & 28.81 & 35.14 & 49.80 & 65.96 & 37.06 & 47.53 & 47.08 & 67.10 & 214.71 & 321.90 \\
& & $\checkmark$ & \textbf{27.52} & \textbf{33.30} & \textbf{40.86} & \textbf{55.34} & \textbf{33.12} & \textbf{42.00} & \textbf{40.55} & \textbf{56.84} & \textbf{91.13} & \textbf{151.58} \\
\midrule
\multirow{6}{*}{\modeldense{OPT-1.3B}{14.62}{16.07}}
& \multirow{2}{*}{SparseGPT} & $\times$ & 27.20 & 27.15 & 30.11 & 36.23 & 27.24 & 29.58 & \textbf{29.92} & 39.36 & 48.76 & 96.05 \\
& & $\checkmark$ & \textbf{27.11} & \textbf{26.52} & \textbf{29.30} & \textbf{33.55} & \textbf{26.51} & \textbf{27.74} & 29.97 & \textbf{38.70} & \textbf{44.98} & \textbf{87.47} \\
\cmidrule(lr){2-13}
& \multirow{2}{*}{Wanda} & $\times$ & \textbf{18.88} & 22.42 & 27.16 & 31.85 & \textbf{22.07} & 25.88 & 25.34 & 34.24 & 91.69 & 118.69 \\
& & $\checkmark$ & 18.96 & \textbf{22.31} & \textbf{26.89} & \textbf{31.41} & 22.16 & \textbf{25.69} & \textbf{24.99} & \textbf{33.44} & \textbf{77.60} & \textbf{107.89} \\
\cmidrule(lr){2-13}
& \multirow{2}{*}{OBR} & $\times$ & \textbf{25.84} & 22.98 & \textbf{26.95} & 32.57 & 25.99 & 29.91 & 30.03 & 43.27 & 53.89 & 129.83 \\
& & $\checkmark$ & 26.10 & \textbf{22.76} & 27.31 & \textbf{32.03} & \textbf{25.63} & \textbf{28.03} & \textbf{29.20} & \textbf{40.20} & \textbf{46.86} & \textbf{99.44} \\
\midrule
\multirow{6}{*}{\modeldense{OPT-2.7B}{12.47}{14.34}}
& \multirow{2}{*}{SparseGPT} & $\times$ & 12.84 & 17.20 & 14.83 & 21.99 & 13.63 & 19.01 & 14.39 & 21.61 & 21.57 & 44.14 \\
& & $\checkmark$ & \textbf{12.82} & \textbf{17.16} & \textbf{14.67} & \textbf{21.51} & \textbf{13.55} & \textbf{18.89} & \textbf{14.24} & \textbf{21.25} & \textbf{20.33} & \textbf{39.70} \\
\cmidrule(lr){2-13}
& \multirow{2}{*}{Wanda} & $\times$ & 13.86 & 18.49 & 19.85 & \textbf{26.52} & 15.98 & 21.15 & 18.29 & \textbf{27.13} & 229.15 & 269.08 \\
& & $\checkmark$ & \textbf{13.80} & \textbf{18.38} & \textbf{19.32} & 26.57 & \textbf{15.84} & \textbf{21.08} & \textbf{18.01} & 27.16 & \textbf{164.08} & \textbf{221.71} \\
\cmidrule(lr){2-13}
& \multirow{2}{*}{OBR} & $\times$ & 12.82 & 17.89 & 14.91 & 23.42 & 13.67 & 20.09 & 14.88 & 24.77 & 24.89 & 55.70 \\
& & $\checkmark$ & \textbf{12.80} & \textbf{17.76} & \textbf{14.66} & \textbf{22.55} & \textbf{13.58} & \textbf{19.74} & \textbf{14.62} & \textbf{23.69} & \textbf{21.19} & \textbf{44.06} \\
\bottomrule
\end{tabular*}}
\caption{Additional perplexity results on the remaining OPT models (OPT-125M through OPT-2.7B; OPT-6.7B is reported in Table~\ref{tab:ppl_results}). PPL ($\downarrow$) is
reported on WikiText-2 (WT2) and C4. The 50\% block includes unstructured,
2:4, and 4:8 pruning at the same overall sparsity, while the 60\% and 70\%
blocks use unstructured pruning. Dense WT2/C4 PPL is shown below each model.
The symbols $\times$ and $\checkmark$ denote the original pruner and the same
pruner augmented with CoPE, respectively. Within each matched pair, the lower PPL is shown in bold.}
\label{tab:supp_opt_ppl}
\end{table*}

Table~\ref{tab:supp_opt_ppl} reports perplexity results for the remaining four
OPT models (OPT-125M through OPT-2.7B), complementing OPT-6.7B in
Table~\ref{tab:ppl_results}. Across these models, CoPE achieves consistent
perplexity gains in the vast majority of configurations, with the improvements
becoming particularly pronounced and uniform in the high-sparsity regime, such
as 70\% unstructured sparsity. These results confirm that the residual-based
objective shift generalizes across model scales, pruning criteria, and sparsity
structures: occasional minor variations at lower sparsity are substantially
outweighed by the increasingly marked gains as compression becomes more
aggressive.

\subsection{Detailed Zero-Shot Accuracy}
\label{sec:supp_zeroshot}

Perplexity directly measures token-level likelihood, but it does not fully
characterize downstream task performance. We therefore complement the
perplexity evaluation with the task-level zero-shot accuracies in
Table~\ref{tab:supp_zeroshot_detailed}, which expands the average accuracies in
Table~\ref{tab:zeroshot_avg} into six individual benchmarks and additionally
includes LLaMA-3.2-3B under the same paired protocol. Overall, CoPE improves
the average zero-shot accuracy across almost all matched settings (with an
average gain of 0.43 percentage points). While individual tasks exhibit small,
model-dependent fluctuations, the overall trend demonstrates that CoPE's
substantial perplexity reductions do not come at the expense of downstream
capability; instead, it consistently preserves or moderately improves the
zero-shot accuracy of the underlying pruned model.

\begin{table*}[p]
\centering
\begingroup
\small
\setlength{\tabcolsep}{2.6pt}
\renewcommand{\arraystretch}{1.00}
\begin{tabular*}{\textwidth}{@{\extracolsep{\fill}}llcrrrrrrrr@{}}
\toprule
Model & Pruner & CoPE & PIQA & BoolQ & HellaSwag & ARC-e & ARC-c & WinoGrande & Avg. \\
\midrule
\multirow{6}{*}{LLaMA-3.2-1B}
& \multirow{2}{*}{SparseGPT} & $\times$ & 55.39 & 49.42 & \textbf{30.66} & 35.10 & \textbf{22.44} & \textbf{50.59} & 40.60 \\
& & $\checkmark$ & \textbf{55.55} & \textbf{53.03} & 30.16 & \textbf{36.15} & 21.33 & 49.88 & \textbf{41.02} \\
\cmidrule(lr){2-10}
& \multirow{2}{*}{Wanda} & $\times$ & 53.16 & 37.80 & 28.36 & 28.66 & \textbf{22.01} & 48.54 & 36.42 \\
& & $\checkmark$ & \textbf{53.43} & \textbf{39.97} & \textbf{28.71} & \textbf{29.84} & 21.33 & \textbf{51.14} & \textbf{37.40} \\
\cmidrule(lr){2-10}
& \multirow{2}{*}{OBR} & $\times$ & \textbf{56.04} & 41.16 & 30.45 & \textbf{33.04} & 20.99 & \textbf{52.57} & 39.04 \\
& & $\checkmark$ & 55.11 & \textbf{43.33} & \textbf{30.46} & 32.95 & \textbf{21.59} & 52.01 & \textbf{39.24} \\
\midrule
\multirow{6}{*}{LLaMA-3.2-3B}
& \multirow{2}{*}{SparseGPT} & $\times$ & \textbf{57.89} & 60.31 & 33.81 & 37.71 & 21.67 & 50.12 & 43.59 \\
& & $\checkmark$ & 57.83 & \textbf{60.61} & \textbf{34.49} & \textbf{37.92} & \textbf{21.76} & \textbf{51.38} & \textbf{44.00} \\
\cmidrule(lr){2-10}
& \multirow{2}{*}{Wanda} & $\times$ & 54.62 & 44.77 & 29.29 & 30.85 & \textbf{21.84} & 48.62 & 38.33 \\
& & $\checkmark$ & \textbf{55.06} & \textbf{48.07} & \textbf{29.71} & \textbf{31.14} & 21.76 & \textbf{48.93} & \textbf{39.11} \\
\cmidrule(lr){2-10}
& \multirow{2}{*}{OBR} & $\times$ & 55.88 & \textbf{57.77} & 31.84 & 33.25 & \textbf{20.65} & 50.51 & 41.65 \\
& & $\checkmark$ & \textbf{57.94} & 57.65 & \textbf{31.94} & \textbf{34.81} & 20.31 & \textbf{50.91} & \textbf{42.26} \\
\midrule
\multirow{6}{*}{OPT-6.7B}
& \multirow{2}{*}{SparseGPT} & $\times$ & 62.68 & 61.07 & 41.99 & 45.33 & \textbf{25.34} & \textbf{55.80} & 48.70 \\
& & $\checkmark$ & \textbf{63.55} & \textbf{61.35} & \textbf{42.10} & \textbf{45.83} & 25.17 & 55.56 & \textbf{48.93} \\
\cmidrule(lr){2-10}
& \multirow{2}{*}{Wanda} & $\times$ & 54.57 & 58.53 & 28.67 & 31.86 & 20.90 & 49.17 & 40.62 \\
& & $\checkmark$ & \textbf{57.34} & \textbf{62.17} & \textbf{29.82} & \textbf{33.84} & \textbf{21.16} & \textbf{50.12} & \textbf{42.41} \\
\cmidrule(lr){2-10}
& \multirow{2}{*}{OBR} & $\times$ & 60.88 & 57.49 & 40.41 & 42.63 & \textbf{24.83} & \textbf{55.72} & 46.99 \\
& & $\checkmark$ & \textbf{61.53} & \textbf{58.20} & \textbf{40.47} & \textbf{44.07} & 24.57 & 55.25 & \textbf{47.35} \\
\midrule
\multirow{6}{*}{LLaMA-2-7B}
& \multirow{2}{*}{SparseGPT} & $\times$ & \textbf{57.89} & 58.23 & \textbf{35.62} & 35.56 & 23.55 & 53.04 & 43.98 \\
& & $\checkmark$ & 57.62 & \textbf{59.45} & 35.58 & \textbf{36.03} & \textbf{24.32} & \textbf{54.70} & \textbf{44.62} \\
\cmidrule(lr){2-10}
& \multirow{2}{*}{Wanda} & $\times$ & \textbf{52.83} & \textbf{55.93} & \textbf{29.80} & 29.55 & \textbf{21.93} & 48.70 & \textbf{39.79} \\
& & $\checkmark$ & 52.72 & 46.51 & 29.03 & \textbf{30.35} & 21.67 & \textbf{50.67} & 38.49 \\
\cmidrule(lr){2-10}
& \multirow{2}{*}{OBR} & $\times$ & \textbf{58.60} & \textbf{61.87} & 36.75 & 39.73 & \textbf{25.43} & 54.22 & 46.10 \\
& & $\checkmark$ & 58.49 & 61.59 & \textbf{37.28} & \textbf{40.36} & 24.15 & \textbf{54.93} & \textbf{46.13} \\
\bottomrule
\end{tabular*}
\endgroup

\caption{Detailed zero-shot accuracy at 70\% unstructured sparsity.
Accuracy (\%, $\uparrow$) is reported on PIQA, BoolQ, HellaSwag, ARC-easy
(ARC-e), ARC-challenge (ARC-c), and WinoGrande, together with their unweighted
average. All models are calibrated on WikiText-2. The symbols $\times$ and
$\checkmark$ denote the original pruner and the same pruner augmented with
CoPE, respectively. Within each matched pair, the higher accuracy is shown in bold.}
\label{tab:supp_zeroshot_detailed}
\end{table*}

\end{document}